\documentclass[10pt,twocolumn,letterpaper]{article}

\usepackage[pagenumbers]{wacv} % To force page numbers, e.g. for an arXiv version

\definecolor{wacvblue}{rgb}{0.21,0.49,0.74}
\usepackage[pagebackref,breaklinks,colorlinks,allcolors=wacvblue]{hyperref}
\usepackage{bbm}
\usepackage{algorithm}
\usepackage{dsfont}
\usepackage{algpseudocode}
\usepackage{graphicx}
\usepackage[table]{xcolor}
\usepackage{multirow}
\usepackage{pifont}
\usepackage{tikz}
\newcommand{\ppm}{\,\tiny$\pm$}
\newcommand{\Supp}{Supp. Materials\xspace}
\newcommand{\rev}[1]{#1}
\def\wacvPaperID{****} %changed to new resubmission id% *** Enter the WACV Paper ID here
\def\confName{WACV}
\def\confYear{2027}

\title{Sparse Gradient Merging for Test-Time Adaptation of Vision-Language Models}

\author{Nicolas Richet\textsuperscript{1,2} \quad Nairouz Mrabah\textsuperscript{1} \quad Ismail Ben Ayed\textsuperscript{1} \quad Eric Granger\textsuperscript{1}\\ \textsuperscript{1}LIVIA, Department of Systems Engineering, \'{E}TS Montreal, Canada\\ \textsuperscript{2}Université Paris-Saclay, CNRS, ENS Paris-Saclay, LMF, Gif-sur-Yvette, France\\[3pt] {\tt\small nicolas.richet.1@ens.etsmtl.ca, mrabah.nairouz@livia.etsmtl.ca}\\ {\tt\small \{ismail.benayed,eric.granger\}@etsmtl.ca} }

\begin{document}
\maketitle
\begin{abstract}
Pre-trained vision-language models like CLIP exhibit strong zero-shot generalization capabilities, yet their performance degrades at test time under distribution shift. While test-time adaptation (TTA) has made considerable progress in mitigating this gap, state-of-the-art TTA methods predominantly restrict updates to normalization-layer or prompt parameters, which offer limited representational capacity and confine adaptation to a narrow subset of the model. This restriction limits the degrees of freedom available for adaptation and may be insufficient for some distribution shifts.
In this paper, we introduce test-time sparse gradient merging (TTSGM), a TTA method that aggregates gradient signals from multiple text templates to select and update a sparse set of parameters over the entire vision encoder. By merging template gradients through magnitude-based selection and sign aggregation, TTSGM ranks coordinates by mean absolute normalized gradient and assigns directions from the sign of the mean normalized gradient. This enables targeted adaptation beyond normalization layers without the instability of dense updates. Extensive experiments\footnote{Our code is available at \href{https://github.com/nicolas-richet/TTSGM}{github.com/nicolas-richet/TTSGM}} across corrupted-image and fine-grained classification benchmarks show that TTSGM outperforms state-of-the-art TTA methods, without requiring additional learnable parameters.
\end{abstract}

\section{Introduction} \label{sec:intro}

Contrastive vision--language models (VLMs), such as CLIP~\cite{radford2021learningtransferablevisualmodels}, perform zero-shot recognition by matching image embeddings with text embeddings derived from class descriptions. This capability reduces the need for task-specific supervised training. Yet, accuracy can degrade under distribution shift. This degradation appears under natural shifts and common corruptions, where the test distribution differs from the data seen during pre-training. Test-time adaptation (TTA) addresses this setting by adapting a deployed model using only unlabeled test inputs. It assumes no access to source-domain data and no target labels.

We study \emph{batch-transductive episodic} TTA for CLIP. In this protocol, each unlabeled test batch defines one episode. The model is initialized from the same pre-trained checkpoint, adapted using all samples in the current batch, and evaluated on that batch. The adapted state is then discarded before the next batch. This protocol is used by CLIPArTT~\cite{hakim2024cliparttadaptationclipnew} and WATT~\cite{osowiechi2024wattweightaveragetesttime}. It differs from online or continual TTA, where the adapted state is propagated through a stream of batches~\cite{wang2021tentfullytesttimeadaptation}. Episodic TTA avoids long-term drift across unrelated test batches. It also makes each episode difficult, since adaptation must be reliable from a small unlabeled batch. This is especially important because early stopping and hyperparameter selection are challenging without labels~\cite{cygert2024realisticevaluationtesttimeadaptation}.

\begin{figure*}[!t]
    \centering
    \begin{subfigure}{0.51\linewidth}
        \includegraphics[width=\linewidth]{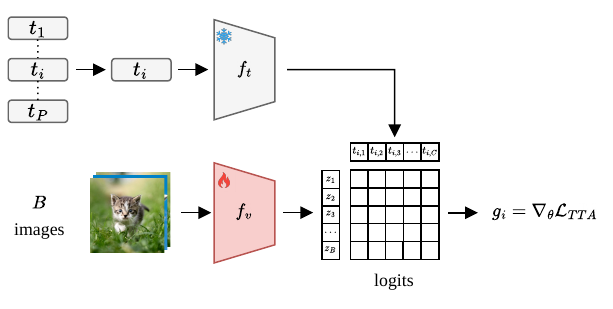}
        \caption{Template-gradient computation.}
        \label{fig:main-a}
    \end{subfigure}
    \tikz{\draw[densely dashed, thick](0,5.3) -- (0,0);}
    \begin{subfigure}{0.47\linewidth}
        \includegraphics[width=\linewidth]{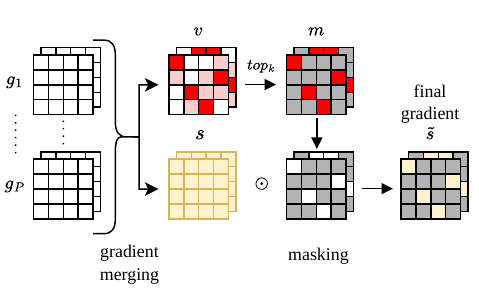}
        \caption{Multi-template gradient merging.}
        \label{fig:main-b}
    \end{subfigure}
    \caption{\textbf{Overview of TTSGM.}
    (a) Each text template defines class prompts, logits, a TTA loss, and a gradient $g_i$ with respect to the adapted vision-encoder weights.
    (b) The normalized template gradients $\{g_1,\ldots,g_P\}$ are merged into an importance score $v$ and a direction score $s$. The mask $m$ keeps the top-$k$ coordinates of $v$. The final update applies the signed direction only on the masked coordinates.}
    \label{fig:main}
\end{figure*}

Most TTA methods control unsupervised update noise by limiting the degrees of freedom available during adaptation. Prompt-tuning methods optimize a small set of textual parameters~\cite{shu2022testtimeprompttuningzeroshot,yoon2024ctptcalibratedtesttimeprompt,sharifdeen2025otptorthogonalityconstraintscalibrating}. CLIPArTT~\cite{hakim2024cliparttadaptationclipnew} updates normalization parameters using transductive pseudo-labels. WATT~\cite{osowiechi2024wattweightaveragetesttime} adapts multiple template-specific models and averages their weights. TPS~\cite{sui_just_2024} and STS~\cite{dafnis2025testtimespectrumawarelatentsteering} keep both encoders frozen and adapt in the shared embedding space. Low-rank methods give more capacity, but their ranks and module locations are fixed before observing the current test batch~\cite{hu2021loralowrankadaptationlarge,imam2024testtimelowrankadaptation}. These parameter-efficient designs improve stability by reducing the number of trainable parameters. However, they allocate capacity in advance. Dense fine-tuning has the opposite limitation. It offers broad capacity, but it is costly and more vulnerable to pseudo-label noise. Therefore, we seek a data-driven alternative. This alternative consists of selecting a small update support from a large pool of pre-trained weights, conditioned on the current batch.

\begin{figure}[h]
    \centering
    \includegraphics[width=0.8\linewidth]{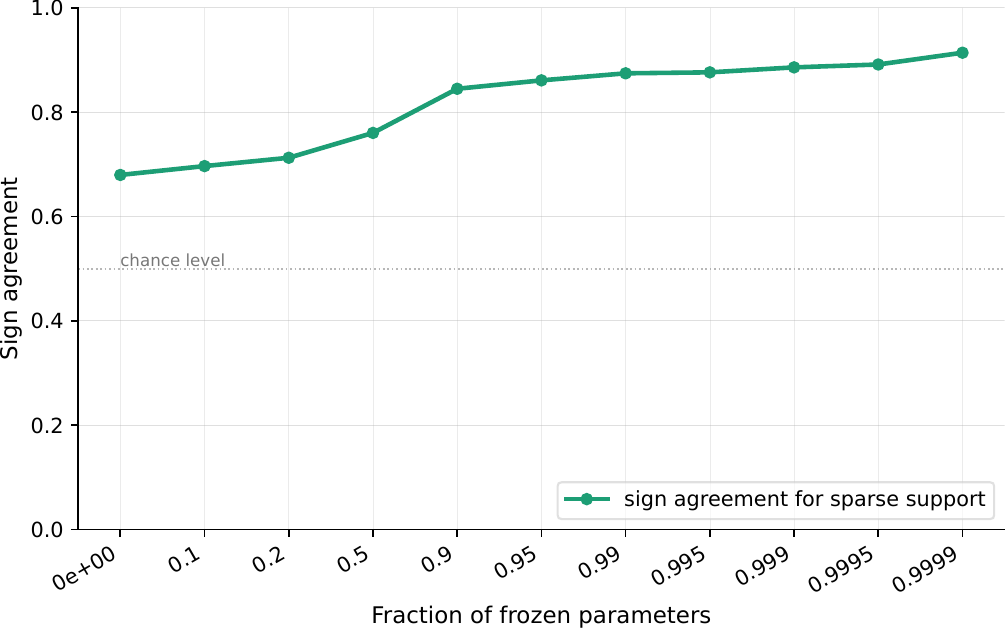}
    \caption{\textbf{TTA gradient sign agreement with a supervised oracle under different sparsity ratios.} Coordinates are selected using the magnitude of the unsupervised TTA gradient.}
    \label{fig:sign_metrics}
\end{figure}

The central challenge is that TTA gradients are not supervised gradients. Their magnitudes and directions can be distorted by pseudo-label errors, template sensitivity, and domain shift. In this context, we use gradient magnitude only for support selection, and we use gradient sign for the update direction. \Cref{fig:sign_metrics} gives an oracle diagnostic for this design. We compare the sign of a gradient from the transductive TTA loss~\cite{hakim2024cliparttadaptationclipnew,osowiechi2024wattweightaveragetesttime} with the sign of a fully supervised cross-entropy gradient on the same batch. Coordinates are selected by unsupervised gradient magnitude. The sparsity ratio is the fraction of frozen candidate coordinates, so larger values imply smaller update supports. Sign agreement with the supervised gradient increases as the support becomes sparser. This suggests that high-magnitude TTA coordinates preserve more reliable directions than the dense gradient. It also supports sign-based updates, which avoid relying on noisy gradient scales. This conclusion is consistent with sign-based optimization under noisy gradients~\cite{bernstein2018signsgdcompressedoptimisationnonconvex}. \rev{Our ablation in \cref{tab:ablation_optimizer} shows that sign-based updates achieve competitive accuracy with sparse Adam while incurring no optimizer state overhead.}

Text templates provide another useful source of signal. Different templates induce different text embeddings, pseudo-labels, losses, and gradients. This creates variance, but it also exposes which parameter directions are stable across prompt formulations. WATT~\cite{osowiechi2024wattweightaveragetesttime} reduces this variance by adapting separate template-specific models and merging their weights. We take a different view. We use template-specific gradients as a consensus signal within each adaptation step. Parameters that receive consistently large gradients across templates are selected for adaptation, and the averaged gradient sign determines the update direction. This keeps a single adapted model and turns template agreement into a data-driven rule for both parameter selection and signed optimization.

The proposed method, entitled \emph{Test-Time Sparse Gradient Merging} (TTSGM), is illustrated in \cref{fig:main}. TTSGM keeps the transductive pseudo-target and loss used by prior CLIP TTA methods, CLIPArTT~\cite{hakim2024cliparttadaptationclipnew} and WATT~\cite{osowiechi2024wattweightaveragetesttime}. For each template, it computes and normalizes a separate loss gradient with respect to the vision encoder's attention and MLP weights. At the first adaptation step, the mean absolute normalized gradient selects a static, batch-conditioned mask. At every step, the sign of the mean normalized gradient gives the update direction for that mask. The text encoder remains frozen. TTSGM introduces no adapter parameters, and the model is reset after each batch. We also define a single-template variant, \emph{Test-Time Sparse Gradient Optimization} (TTSGO), which removes template merging. TTSGO provides a direct baseline for measuring the benefit of multi-template aggregation.

Our contributions are summarized as follows:
\textbf{(1)} We introduce TTSGM, a parameter-efficient method for batch-transductive episodic TTA of CLIP. It selects a sparse, batch-conditioned subset of vision-encoder parameters from a broad candidate pool. It resolves template conflicts through a signed gradient consensus. It requires no additional trainable parameters and no fixed low-rank or prompt subspace.
\textbf{(2)} We provide an oracle diagnostic and ablations showing that sparse TTA gradients preserve reliable update directions. This motivates the proposed magnitude-based support selection and sign-based update rule. We also study single-template adaptation, static versus dynamic masks, sign versus magnitude updates, alternative merging rules, number of templates, and test-batch size.
\textbf{(3)} We show that TTSGM outperforms state-of-the-art episodic TTA methods across backbones and distribution shifts. The evaluation includes natural shifts, synthetic corruptions, and fine-grained classification datasets. We further report adaptation curves to assess stability across iteration counts.

\section{Related Work}
\label{sec:related_works}

\noindent \textbf{Test-time adaptation for vision--language models.}
Test-time adaptation (TTA) adapts a deployed model using unlabeled target samples. It assumes no access to source data and no target labels at adaptation time. This setting differs from unsupervised domain adaptation, where source data are usually available during training or adaptation. TENT~\cite{wang2021tentfullytesttimeadaptation} formalized fully test-time adaptation through entropy minimization over a stream of test batches. The adapted state is carried forward in that setting. We instead study batch-transductive episodic TTA, as used by CLIPArTT~\cite{hakim2024cliparttadaptationclipnew} and WATT~\cite{osowiechi2024wattweightaveragetesttime}. Each unlabeled batch defines one episode. The model is adapted on that batch, evaluated on the same batch, and then reset before the next episode. This protocol avoids error accumulation across unrelated batches. It also makes adaptation difficult, because there is no labeled validation signal for early stopping or hyperparameter selection~\cite{cygert2024realisticevaluationtesttimeadaptation}.

Several CLIP TTA methods restrict adaptation to prompts, normalization layers, or latent embeddings. TPT~\cite{shu2022testtimeprompttuningzeroshot} optimizes prompt tokens from augmented views of a single test image. C-TPT~\cite{yoon2024ctptcalibratedtesttimeprompt} and O-TPT~\cite{sharifdeen2025otptorthogonalityconstraintscalibrating} improve calibration for prompt tuning. DiffTPT~\cite{feng2023diversedataaugmentationdiffusions} increases augmentation diversity using diffusion models. PromptAlign~\cite{hassan2024alignpromptstesttimeprompting} aligns prompt-token statistics under distribution shift. CLIPArTT~\cite{hakim2024cliparttadaptationclipnew} uses a transductive pseudo-label loss to update normalization parameters. WATT~\cite{osowiechi2024wattweightaveragetesttime} adapts separate template-specific models and averages their weights. TPS~\cite{sui_just_2024} and STS~\cite{dafnis2025testtimespectrumawarelatentsteering} avoid encoder backpropagation by adapting in the shared embedding space. These methods improve stability by limiting the trainable variables. Their adaptation capacity is fixed by the prompt length, the normalization layers, or the dimension of the embedding-space shift. TTSGM follows a different principle. It selects a sparse subset of pre-trained vision-encoder weights from the current batch and the current set of text templates.

Test-time training (TTT) is related but has different requirements. It equips the model with an auxiliary self-supervised objective before deployment. Examples include rotation prediction~\cite{sun2020testtimetrainingselfsupervisiongeneralization}, masked-image reconstruction~\cite{gandelsman2022testtimetrainingmaskedautoencoders,kojima2025loratttlowranktesttimetraining}, and normalizing-flow objectives~\cite{osowiechi2022tttflowunsupervisedtesttimetraining}. These methods can be effective under shifts, but they usually require a dedicated training stage. This requirement limits their direct use with off-the-shelf CLIP models.

\noindent \textbf{Low-rank adaptation.}
Low-rank parameter-efficient fine-tuning adapts large models without dense retraining. LoRA~\cite{hu2021loralowrankadaptationlarge} represents each trainable weight update with low-rank factors. DoRA~\cite{liu2024doraweightdecomposedlowrankadaptation} separates weight magnitude from direction and applies low-rank adaptation to the direction. VeRA~\cite{kopiczko2024veravectorbasedrandommatrix} freezes random projection matrices and learns only scaling vectors. These methods reduce the number of optimized parameters. They also make adaptation feasible when memory is limited.

Low-rank adaptation has also been applied to vision--language models. CLIP-LoRA~\cite{zanella2024lowrankfewshotadaptationvisionlanguage} adapts CLIP in few-shot settings. Test-time low-rank adaptation~\cite{imam2024testtimelowrankadaptation} uses confidence maximization for zero-shot generalization. LoRA-TTT~\cite{kojima2025loratttlowranktesttimetraining} combines low-rank modules with test-time training. These methods provide more capacity than prompt-only or normalization-only updates. However, the adapted modules and ranks are fixed before observing the test batch. They also introduce additional trainable parameters. TTSGM does not add adapters. It directly updates selected coordinates of the pre-trained vision encoder. The selected coordinates are chosen from a broad candidate pool using the unsupervised gradients of the current episode.

\noindent \textbf{Sparse and sign-based optimization.}
Sparse adaptation updates only a small subset of parameters. SAFT~\cite{nguyen2024saftoutofdistributiongeneralizationfinetuning} selects weights using gradient magnitudes for few-shot CLIP fine-tuning. SO~\cite{Mrabah_2025_ICCV} studies sparse optimization through random and importance-based pruning of gradients and moments in CLIP few-shot adaptation. These works show that sparse updates can compete with low-rank updates in data-constrained regimes. Their setting is not the same as episodic TTA for CLIP. In episodic TTA, the optimization signal comes from unlabeled target batches. It is affected by pseudo-label noise, template sensitivity, and domain shift.

TTSGM uses sparsity to control this noisy signal. Gradient magnitude is used only to select the update support. The update itself uses the gradient sign. This choice is related to signSGD~\cite{bernstein2018signsgdcompressedoptimisationnonconvex}, which studies optimization with coordinate-wise gradient signs. Our setting differs in two ways. First, the gradients are produced by an unsupervised transductive TTA objective. Second, the sign is computed after normalizing and merging gradients from multiple text templates. Thus, the sign acts as a consensus direction over prompt-induced views of the same test batch.

\noindent \textbf{Model merging and template aggregation.}
Combining several models or update signals is a relevant strategy for improving robustness. SWA~\cite{izmailov2019averagingweightsleadswider} averages weights along one optimization trajectory to find wider optima. TIES-Merging~\cite{yadav2023tiesmergingresolvinginterferencemerging} addresses interference when merging independently fine-tuned models. It removes low-magnitude changes and resolves sign conflicts before aggregation. These methods show that both sparsity and sign agreement matter when several update sources are combined.

Prompt templates create such update sources for CLIP. Different templates induce different text embeddings, pseudo-labels, and gradients. WATT~\cite{osowiechi2024wattweightaveragetesttime} exploits this diversity by running template-specific adaptation trajectories and averaging the resulting weights. TTSGM moves the aggregation step from weight space to gradient space. It normalizes template-specific gradients, selects coordinates by their mean absolute response, and updates the selected coordinates by the sign of their mean. This yields one sparse signed update per adaptation step. It avoids maintaining several adapted models while preserving the benefits of template-level consensus.
\section{Proposed Methods}
\label{sec:method}

\subsection{Episodic CLIP Test-Time Adaptation}
\label{subsec:episodic_tta}

Let $\mathcal B=\{x_i\}_{i=1}^{B}$ be an unlabeled test batch and let $\mathcal Y=\{1,\ldots,C\}$ denote the class set. Each batch is one adaptation episode. At the beginning of an episode, the model is initialized from the same pretrained CLIP checkpoint. The model is adapted using only $\mathcal B$, predicts the labels of the same batch, and is reset before the next batch.

CLIP contains an image encoder $f_{\mathrm v}$ and a text encoder $f_{\mathrm t}$~\cite{radford2021learningtransferablevisualmodels}. We adapt only a candidate set of attention and MLP weights in the image encoder. These trainable coordinates are concatenated into $\Theta\in\mathbb R^{d}$. All remaining image-encoder parameters and the full text encoder are denoted by $\Psi$ and remain fixed. Let $\Theta_t$ be the trainable weights after adaptation step $t$.

We use $P$ text templates $\{\pi_q\}_{q=1}^{P}$. For class $j$ and template $q$, let
\begin{equation}
\mathbf u_{q,j}=\frac{f_{\mathrm t}(\pi_q(j);\Psi)}{\|f_{\mathrm t}(\pi_q(j);\Psi)\|_2}
\end{equation}
be the normalized text embedding. The class prototype used for final prediction averages the template embeddings,
\begin{equation}
\bar{\mathbf u}_{j}=\frac{\sum_{q=1}^{P}\mathbf u_{q,j}}{\left\|\sum_{q=1}^{P}\mathbf u_{q,j}\right\|_2}.
\end{equation}
For image $x_i$, define the normalized image embedding
\begin{equation}
\mathbf z_i(\Theta_t)=\frac{f_{\mathrm v}(x_i;\Theta_t,\Psi)}{\|f_{\mathrm v}(x_i;\Theta_t,\Psi)\|_2}.
\end{equation}
With CLIP logit scale $\gamma$, the prediction probabilities are
\begin{equation}
 p_{\Theta_t}(y=j\mid x_i)=
 \frac{\exp\{\gamma\mathbf z_i(\Theta_t)^{\top}\bar{\mathbf u}_{j}\}}
 {\sum_{c=1}^{C}\exp\{\gamma\mathbf z_i(\Theta_t)^{\top}\bar{\mathbf u}_{c}\}} .
\label{eq:clip_prediction_prob}
\end{equation}

\subsection{Transductive Adaptation Objective}
\label{subsec:tta_objective}

TTSGM uses the batch-transductive pseudo-target construction of WATT~\cite{osowiechi2024wattweightaveragetesttime}, which builds on CLIPArTT~\cite{hakim2024cliparttadaptationclipnew}. This loss is not our contribution. It provides the unsupervised signal that our optimizer uses.

For template $q$ at step $t$, the current model assigns a pseudo-class
\begin{equation}
\hat y_{q,i,t}=\arg\max_{j\in\mathcal Y}\ \mathbf z_i(\Theta_t)^{\top}\mathbf u_{q,j}
\end{equation}
to each image. Let $\mathbf r_{q,i,t}=\mathbf u_{q,\hat y_{q,i,t}}$ be the corresponding instance-specific text embedding. Stack the image embeddings and instance-specific text embeddings as
$\mathbf Z_t=[\mathbf z_1(\Theta_t),\ldots,\mathbf z_B(\Theta_t)]^{\top}$ and
$\mathbf R_{q,t}=[\mathbf r_{q,1,t},\ldots,\mathbf r_{q,B,t}]^{\top}$.
The image-to-image and text-to-text similarity matrices are
\begin{equation}
\mathbf S^{\mathrm v}_{t}=\mathbf Z_t\mathbf Z_t^{\top},\qquad
\mathbf S^{\mathrm r}_{q,t}=\mathbf R_{q,t}\mathbf R_{q,t}^{\top}.
\end{equation}
The row-wise pseudo-target matrix is
\begin{equation}
\mathbf Q_{q,t}=\operatorname{softmax}_{\mathrm{row}}
\left(\frac{\mathbf S^{\mathrm v}_{t}+\mathbf S^{\mathrm r}_{q,t}}{2\tau_{\mathrm{tta}}}\right)
\in[0,1]^{B\times B},
\label{eq:watt_pseudotarget}
\end{equation}
where $\tau_{\mathrm{tta}}>0$ is the transduction temperature. \rev{$\mathbf{ Q_{q,t}}$ is treated as a constant when differentiating $\mathcal{L}_{q,t}$ with respect to $\Theta_t$}. The transductive logits are
\begin{equation}
\mathbf A_{q,t}=\gamma\mathbf Z_t\mathbf R_{q,t}^{\top}\in\mathbb R^{B\times B}.
\end{equation}
For matrices $\mathbf Q$ and $\mathbf A$ with $B$ rows, define
\begin{equation}
\operatorname{CE}_{\mathrm{row}}(\mathbf Q,\mathbf A)
= -\frac{1}{B}\sum_{i=1}^{B}\sum_{h=1}^{B}
\mathbf Q_{i,h}\log\left[\operatorname{softmax}_{\mathrm{row}}(\mathbf A)\right]_{i,h}.
\end{equation}
The template-specific adaptation loss is
\begin{equation}
\mathcal L_{q,t}(\Theta_t;\mathcal B)
=\operatorname{CE}_{\mathrm{row}}(\mathbf Q_{q,t},\mathbf A_{q,t}).
\label{eq:template_tta_loss}
\end{equation}

\subsection{Layerwise Sign-Sparse Parameter Selection}
\label{subsec:layerwise_selection}

For each template, TTSGM computes a dense gradient with respect to the candidate trainable coordinates,
\begin{equation}
\mathbf g_{q,t}=\nabla_{\Theta}\mathcal L_{q,t}(\Theta_t;\mathcal B)\in\mathbb R^{d}.
\label{eq:template_gradient}
\end{equation}
The coordinate set $\{1,\ldots,d\}$ is partitioned into disjoint blocks $\{\mathcal I_r\}_{r=1}^{R}$, where each block corresponds to one trainable tensor. Let $d_r=|\mathcal I_r|$. Template gradients are normalized at tensor-level before merging,
\begin{equation}
\hat{\mathbf g}^{(r)}_{q,t}=\frac{\mathbf g^{(r)}_{q,t}}{\|\mathbf g^{(r)}_{q,t}\|_2+\epsilon},
\label{eq:gradient_normalization}
\end{equation}
with $\epsilon>0$ for numerical stability. The merged magnitude score and merged signed direction are
\begin{equation}
\mathbf v_t=\frac{1}{P}\sum_{q=1}^{P}|\hat{\mathbf g}_{q,t}|,
\qquad
\bar{\mathbf g}_t=\frac{1}{P}\sum_{q=1}^{P}\hat{\mathbf g}_{q,t}.
\label{eq:merged_gradient_statistics}
\end{equation}

If the implementation specifies a sparsity ratio $\alpha_{\mathrm{sp}}$, then the nominal selected density is $\rho=1-\alpha_{\mathrm{sp}}$. For each block, TTSGM uses the budget
\begin{equation}
k_r=\max\{1,\lfloor\rho d_r\rfloor\}.
\label{eq:block_budget}
\end{equation}
Let $\operatorname{Top}_{k}(\mathbf a_{\mathcal I})$ return the original coordinates in $\mathcal I$ of the $k$ largest entries of a restricted vector, with a fixed tie-breaking rule. Selection is performed within each tensor:
\begin{equation}
S_{t,r}=\operatorname{Top}_{k_r}\!\left((\mathbf v_t)_{\mathcal I_r}\right)\subseteq\mathcal I_r,
\qquad
S_t=\bigcup_{r=1}^{R}S_{t,r}.
\label{eq:blockwise_support}
\end{equation}
The binary mask is $(\mathbf m_t)_a=\mathds{1}\{a\in S_t\}$ for coordinate $a\in\{1,\ldots,d\}$. Selection is performed per tensor. It prevents a large or high-scale tensor from consuming the whole update budget. Because of rounding and the minimum-one rule, the realized selected density $\rho_{\mathrm{eff}}=(\sum_{r=1}^{R}k_r)/d$ can differ from the nominal density $\rho$.

The main TTSGM variant uses a static episode mask. It computes $\mathbf m=\mathbf m_0$ from the first adaptation gradients and reuses this mask for all remaining steps of the same batch. The dynamic variant recomputes $\mathbf m_t$ at every step and is used only as an ablation in our experiments.

\subsection{Sparse Sign Update and TTSGM Algorithm}
\label{subsec:sparse_sign_update}

The sign map is applied elementwise:
\begin{equation}
\operatorname{sgn}(a)=
\begin{cases}
+1, & a>0,\\
0, & a=0,\\
-1, & a<0.
\end{cases}
\label{eq:sign_map}
\end{equation}
At step $t$, TTSGM uses the masked sign direction
\begin{equation}
\mathbf s_t=\mathbf m\odot\operatorname{sgn}(\bar{\mathbf g}_t)
\label{eq:masked_sign_direction}
\end{equation}
and updates only the selected coordinates,
\begin{equation}
\Theta_{t+1}=\Theta_t-\eta \mathbf s_t,
\label{eq:sparse_sign_update}
\end{equation}
where $\eta>0$ is the learning rate. Coordinates outside the mask and all frozen parameters $\Psi$ remain unchanged. No first- or second-moment optimizer state is stored.

\begin{algorithm}[t]
\caption{TTSGM batch adaptation}
\label{alg:ttsgm}
\footnotesize
\begin{algorithmic}[1]
\Require Pretrained CLIP weights $(\Theta_0,\Psi)$, batch $\mathcal B=\{x_i\}_{i=1}^{B}$, templates $\{\pi_q\}_{q=1}^{P}$, steps $T$, \rev{learning rate} $\eta$, selected density $\rho$, blocks $\{\mathcal I_r\}_{r=1}^{R}$
\Ensure Predictions $\{\hat y_i\}_{i=1}^{B}$ for $\mathcal B$
\State Set $\Theta\leftarrow\Theta_0$ and $k_r\leftarrow\max\{1,\lfloor\rho |\mathcal I_r|\rfloor\}$ for each block $r$
\For{$t=0$ \textbf{to} $T-1$}
    \For{$q=1$ \textbf{to} $P$}
        \State Build $\mathbf Q_{q,t}$ and $\mathcal L_{q,t}(\Theta;\mathcal B)$ using Eqs.~\eqref{eq:watt_pseudotarget}--\eqref{eq:template_tta_loss}
        \State $\mathbf g_{q,t}\leftarrow\nabla_{\Theta}\mathcal L_{q,t}(\Theta;\mathcal B)$
        \For{$r=1$ \textbf{to} $R$}
            \State $\hat{\mathbf g}^{(r)}_{q,t}\leftarrow\mathbf g^{(r)}_{q,t}/(\|\mathbf g^{(r)}_{q,t}\|_2+\epsilon)$
        \EndFor
    \EndFor
    \State $\mathbf v_t\leftarrow P^{-1}\sum_{q=1}^{P}|\hat{\mathbf g}_{q,t}|$ and $\bar{\mathbf g}_t\leftarrow P^{-1}\sum_{q=1}^{P}\hat{\mathbf g}_{q,t}$
    \If{$t=0$}
        \For{$r=1$ \textbf{to} $R$}
            \State $S_{0,r}\leftarrow\operatorname{Top}_{k_r}((\mathbf v_0)_{\mathcal I_r})$
        \EndFor
        \State Construct $\mathbf m$ by setting $(\mathbf m)_a\leftarrow\mathds{1}\{a\in\cup_{r=1}^{R}S_{0,r}\}$ for all coordinates $a$
    \EndIf
    \State $\mathbf s_t\leftarrow\mathbf m\odot\operatorname{sgn}(\bar{\mathbf g}_t)$
    \State $\Theta\leftarrow\Theta-\eta \mathbf s_t$
\EndFor
\State $\hat y_i\leftarrow\arg\max_{j\in\mathcal Y}p_{\Theta}(y=j\mid x_i)$ for $i=1,\ldots,B$ using Eq.~\eqref{eq:clip_prediction_prob}
\State Discard adapted $\Theta$ and restore $\Theta_0$ before the next batch
\end{algorithmic}
\end{algorithm}

\subsection{Single-Template Variant: TTSGO}
\label{subsec:ttsgo}

Test-Time Sparse Gradient Optimization (TTSGO) is the single-template specialization of TTSGM. It sets $P=1$ and uses one template $\pi_1$. In our experiments, this template is ``\texttt{a photo of a [\textit{CLASS}]}''. Then $\bar{\mathbf u}_{j}=\mathbf u_{1,j}$, the adaptation loss is $\mathcal L_{1,t}$ from~\cref{eq:template_tta_loss}, and no cross-template merging is performed. With the notation above,
\begin{equation}
\mathbf v_t=|\hat{\mathbf g}_{1,t}|,
\qquad
\bar{\mathbf g}_t=\hat{\mathbf g}_{1,t}.
\label{eq:ttsgo_statistics}
\end{equation}
The per-tensor support selection in~\cref{eq:block_budget,eq:blockwise_support} and the sparse sign update in~\cref{eq:sparse_sign_update} are otherwise unchanged. Gradient normalization multiplies the single gradient by a positive scalar, so it does not change the selected coordinates or the sign direction. TTSGM generalizes TTSGO by replacing the single-template statistics in~\cref{eq:ttsgo_statistics} with the multi-template averages in~\cref{eq:merged_gradient_statistics}.

\begin{table*}[t]
    \centering
    \resizebox{0.91\textwidth}{!}{
    \begin{tabular}{ll|ccccccc|cc}
    \toprule
    \multicolumn{2}{l|}{} & CLIP & TENT & TPT\tiny(BS=32) & CLIPArTT & LoRA & DoRA & \textbf{TTSGO (ours)} & WATT & \textbf{TTSGM (ours)}\\
    \multicolumn{2}{l|}{Multi-Template} & \ding{55} & \ding{55} & \ding{55} & \ding{55} & \ding{55} & \ding{55} & \ding{55} & \ding{51} & \ding{51}\\
    \midrule
    \multicolumn{2}{l|}{CIFAR-10} & 88.76 & \textbf{91.66}\ppm0.14 & 88.06\ppm0.06 & 90.18\ppm0.05 & 89.40\ppm0.03 & 89.43\ppm0.04 & \underline{90.97}\ppm0.16 & 91.07\ppm0.09 & \textbf{92.00}\ppm0.04\\
    \multicolumn{2}{l|}{CIFAR-10.1} & 83.15 & \textbf{88.08}\ppm0.17 & 81.80\ppm0.27 & 86.30\ppm0.54 & 84.55\ppm0.15 & 84.62\ppm0.13 & \underline{87.05}\ppm0.33 & 86.97\ppm0.34 & \textbf{88.35}\ppm0.25\\
    \multicolumn{2}{l|}{CIFAR-100} & 61.70 & 69.63\ppm0.13 & 63.78\ppm0.28 & \underline{69.81}\ppm0.05 & 66.99\ppm0.08& 67.00\ppm0.13 & \textbf{70.08}\ppm0.15 & 70.80\ppm0.04 & \textbf{71.75}\ppm0.25\\
    \midrule
    \multicolumn{2}{l|}{CIFAR-10-C} & 59.26 & 67.54 & 56.80 & \underline{71.11}\rev{\ppm0.06} & 70.89\rev{\ppm0.05} & 70.92 & \textbf{72.99}\rev{\ppm0.03} & 73.86\rev{\ppm0.09} & \textbf{74.80}\rev{\ppm0.03}\\
    \multicolumn{2}{l|}{Tiny-ImageNet-C} & 21.38 & 22.24 & -- & 27.51 & 27.49 & \underline{28.31} & \textbf{30.81} & 33.57 & \textbf{35.42} \\
    \midrule
    \parbox[t]{2mm}{\multirow{16}{*}{\rotatebox[origin=c]{90}{CIFAR-100-C}}}
    & gaussian noise & 14.78 & 14.40\ppm0.20 & 14.03\ppm0.10 & 25.12\ppm0.06 & \underline{26.40}\ppm0.18 & 26.33\ppm0.23 & \textbf{29.49}\ppm0.04 & 32.43\ppm0.21 & \textbf{32.68}\ppm0.34\\
    & shot noise & 15.99 & 17.34\ppm0.23 & 15.25\ppm0.17 & 27.56\ppm0.16 & \underline{29.21}\ppm0.14 & 29.12\ppm0.18 & \textbf{31.87}\ppm0.14 & 34.62\ppm0.05 & \textbf{35.12}\ppm0.32\\
    & impulse noise & 13.83 & 10.00\ppm0.08 & 13.01\ppm0.13 & 25.43\ppm0.20 & 28.16\ppm0.33 & \underline{28.25}\ppm0.18 & \textbf{28.95}\ppm0.16 & 30.15\ppm0.35 & \textbf{31.30}\ppm0.15\\
    & defocus blur & 36.76 & 48.84\ppm0.19 & 37.60\ppm0.17 & 49.94\ppm0.15 & \underline{50.73}\ppm0.31 & 50.58\ppm0.21 & \textbf{51.88}\ppm0.12 & 52.93\ppm0.18 & \textbf{54.01}\ppm0.05\\
    & glass blur & 14.21 & 3.76\ppm0.03 & 16.41\ppm0.02 & 27.64\ppm0.17 & \textbf{30.72}\ppm0.21 & 30.36\ppm0.18 & \underline{30.64}\ppm0.21 & 31.91\ppm0.32 & \textbf{33.65}\ppm0.05\\
    & motion blur & 36.10 & 46.74\ppm0.27 & 37.52\ppm0.23 & \underline{47.85}\ppm0.21 & 47.77\ppm0.07 & 47.53\ppm0.03 & \textbf{49.75}\ppm0.24 & 50.63\ppm0.25 & \textbf{52.52}\ppm0.07\\
    & zoom blur & 40.31 & 51.67\ppm0.23 & 42.99\ppm0.11 & 52.41\ppm0.09 & \underline{52.87}\ppm0.19 & 52.75\ppm0.23 & \textbf{54.90}\ppm0.14 & 55.31\ppm0.31 & \textbf{56.82}\ppm0.17\\
    & snow & 38.92 & 46.94\ppm0.16 & 42.35\ppm0.13 & \underline{49.63}\ppm0.14 & 48.63\ppm0.26 & 48.44\ppm0.29 & \textbf{51.00}\ppm0.08 & 52.63\ppm 0.02 & \textbf{53.37}\ppm0.15\\
    & frost & 40.57 & 44.67\ppm0.14 & 43.31\ppm0.14 & 49.51\ppm0.17 & \underline{50.49}\ppm0.07 & 50.39\ppm0.17 & \textbf{52.29}\ppm0.31 & 53.52\ppm0.02 & \textbf{54.95}\ppm0.16\\
    & fog & 38.00 & 46.70\ppm0.22 & 38.81\ppm0.17 & \underline{48.98}\ppm0.18 & 47.91\ppm0.17 & 47.70\ppm0.14 & \textbf{50.63}\ppm0.16 & 51.56\ppm0.23 & \textbf{53.12}\ppm0.18\\
    & brightness & 48.18 & 60.50\ppm0.20 & 50.23\ppm0.11 & \underline{61.39}\ppm0.08 & 59.45\ppm0.10 & 59.28\ppm0.12 & \textbf{62.03}\ppm0.01 & 63.59\ppm0.30 & \textbf{64.70}\ppm0.11\\
    & contrast & 29.54 & 45.73\ppm0.23 & 28.09\ppm0.09 & 48.69\ppm0.16 & \underline{49.63}\ppm0.26 & 49.50\ppm0.27 & \textbf{51.22}\ppm0.20 & 52.76\ppm0.44 & \textbf{54.90}\ppm0.18\\
    & elastic transform & 26.36 & 32.78\ppm0.19 & 28.12\ppm0.15 & 37.51\ppm0.16 & \underline{37.68}\ppm0.19 & 37.54\ppm0.08 & \textbf{40.48}\ppm0.20 & 41.09\ppm0.23 & \textbf{43.44}\ppm0.09\\
    & pixelate & 22.02 & 26.08\ppm0.22 & 20.43\ppm0.14 & 33.87\ppm0.21 & \underline{35.42}\ppm0.09 & 35.19\ppm0.14 & \textbf{38.55}\ppm0.15 & 40.98\ppm0.07 & \textbf{42.36}\ppm0.18\\
    & jpeg compression & 25.96 & 30.08\ppm0.25 & 28.82\ppm0.09 & 35.89\ppm0.17 & \underline{37.00}\ppm0.03 & 36.90\ppm0.05 & \textbf{37.94}\ppm0.24 & 39.79\ppm0.06 & \textbf{39.81}\ppm0.02\\
    \cmidrule{2-11}
    \rowcolor{blue!15}
    &Average & 29.44 & 35.08 & 30.46 & 41.43\rev{\ppm0.02} & \underline{42.14}\rev{\ppm0.01} & 41.99 & \textbf{44.11}\rev{\ppm0.05} & 45.59\rev{\ppm 0.06} & \textbf{46.85}\rev{\ppm0.03}\\
    \bottomrule
    \end{tabular}}
    \caption{\textbf{Accuracy of TTA methods on natural images and corruptions.}}
    \label{tab:corruptions}
\end{table*}
%%%%%%%%%%%%%%%%%%%%%%%%%%%%%%%%%%%%
\section{Results and Discussion}
\label{sec:results}

\subsection{Experimental Methodology}
\label{sec:experim}

\noindent \textbf{{Datasets.}}
%\subsubsection{Datasets.}
%\label{sec:datasets} 
In our experiments, the effectiveness of TTSGM is evaluated for episodic TTA, meaning that the model's parameters are re-initialized using a source pre-trained model after each batch. TTSGM is compared using image classification datasets with a variety of domain shifts: CIFAR-10 and CIFAR-100 each contain 10,000 natural images and CIFAR-10.1 introduces a natural shift from CIFAR-10. We also evaluate natural corruptions with CIFAR-10/100-C~\cite{CIFAR} and TinyImageNet-C~\cite{TinyImageNetC}, which have 15 different types of corruptions and fine-grained classification with the ten following datasets: FGVC Aircraft (FGV)~\cite{FGVCAircraft}, Caltech101 (Cal)~\cite{Caltech101}, StanfordCars (SCa)~\cite{StanfordCars}, DTD~\cite{DTD}, EuroSAT (EuS)~\cite{EuroSAT}, Flower102 (Flw)~\cite{Flowers102}, Food101 (Foo)~\cite{Food101}, OxfordPets (OPe)~\cite{Pets}, SUN397 (SUN)~\cite{SUN397} and UCF101 (UCF)~\cite{UCF101}.

%\subsubsection{Baseline methods.} 

\noindent \textbf{{Baseline methods.}}
We compare with TPT~\cite{shu2022testtimeprompttuningzeroshot}, CLIPArTT~\cite{hakim2024cliparttadaptationclipnew}, and their customized version of TENT~\cite{wang2021tentfullytesttimeadaptation}. We also compare with WATT~\cite{osowiechi2024wattweightaveragetesttime}, which uses multiple templates. Furthermore, we propose two low-rank baselines for episodic TTA. We leverage the implementations of LoRA~\cite{hu2021loralowrankadaptationlarge} and DoRA~\cite{liu2024doraweightdecomposedlowrankadaptation} from CLIP-LoRA~\cite{zanella2024lowrankfewshotadaptationvisionlanguage} and SO~\cite{Mrabah_2025_ICCV}. We also report TTSGO, the single-template variant defined in~\cref{subsec:ttsgo}, to isolate the effect of multi-template gradient merging.

\noindent \textbf{{Implementation details.}} 
Adaptation is performed with a batch size of 128 and uses ViT-B/32 as the CLIP backbone in all experiments. Experiments with other visual backbones are available in \Supp. We apply TTSGO, TTSGM, and low-rank decompositions to all attention and MLP weights of the vision encoder, which \cref{fig:lora_ablation} shows offers improved performance. We use the Adam~\cite{kingma2017adammethodstochasticoptimization} optimizer for all methods that are not based on sign-sparse optimization. A learning rate of $10^{-3}$ is used for TENT~\cite{wang2021tentfullytesttimeadaptation}, CLIPArTT~\cite{hakim2024cliparttadaptationclipnew}, and WATT~\cite{osowiechi2024wattweightaveragetesttime} as suggested by the authors. For low-rank methods and our method, we use a learning rate of $10^{-4}$ as suggested by other CLIP-based PEFT works~\cite{zanella2024lowrankfewshotadaptationvisionlanguage, Mrabah_2025_ICCV}. \rev{TPT is adapted to episodic TTA following WATT~\cite{osowiechi2024wattweightaveragetesttime}, which uses
a batch size of 32 due to TPT's memory requirements and 4 images augmentations per sample}. We perform adaptation for 10 iterations for all methods as suggested by the authors and set $L=2$ and $M=5$ for WATT. For all single-template methods, we use the text prompt ``\texttt{a photo of a [\textit{CLASS}]}''. For WATT and TTSGM, we use the 8 templates detailed in \Supp. \rev{Similar to previous TTA works, we select our hyperparameters on CIFAR-10-C, fixing $\rho=0.1\%$ for all datasets.}

\subsection{Efficiency Considerations}
\label{subsec:efficiency}

TTSGO and TTSGM adapt a sparse subset of a large candidate pool without adding adapter weights. Both methods store the static mask and the current weights, but they store no Adam-style moment buffers. TTSGM computes $P$ template gradients at each adaptation step and merges them in a single model. This differs from WATT, which maintains template-specific adaptation trajectories before weight averaging. Static selection computes the per-tensor top-$k_r$ operations once per episode, whereas the dynamic ablation repeats this selection at every adaptation step. The measured memory and runtime are reported in~\cref{tab:compute}.
\begin{table}[t]
\centering
\resizebox{\linewidth}{!}{
\begin{tabular}{l|cccc|cc}
\toprule
  & TENT & CLIPArTT & LoRA & \textbf{TTSGO} & WATT & \textbf{TTSGM}\\
\midrule
\# Total parameters & 151M & 151M &  156M &  151M & 151M & 151M\\
\# Targeted parameters & 39.9k & 39.9k & 5.31M & 84.9M & 39.9k & 84.9M\\
\# Trainable parameters & 39.9k & 39.9k & 5.31M & 84.9k & 39.9k & 84.9k\\
Batch-adaptation time (sec) & 1.24 & 8.95 & 5.80 & 1.47 & 8.46 & 8.26\\
Full adaptation time (sec) & 98 & 707 & 458 & 116 & 668 & 653 \\
Memory used (GB) & 3.29 & 3.30 & 7.69 &4.93 & 3.30 & 5.05\\
\bottomrule
\end{tabular}
}
\caption{\textbf{Efficiency of TTA methods.} Comparison over 10 steps on CIFAR-10-C \texttt{Gaussian noise} corruption.}
\label{tab:compute}
\end{table}

%%%%%%%%%%%%%%%
\subsection{Comparison with State-of-the-Art Methods}

\begin{table*}[t]
\centering
\resizebox{0.9\textwidth}{!}{
\begin{tabular}{l|cccccc|cc}
\toprule
 & CLIP & TENT & CLIPArTT & LoRA & DoRA & \textbf{TTSGO (ours)} & WATT & \textbf{TTSGM (ours) }\\
Multi-Template & \ding{55} & \ding{55} & \ding{55} & \ding{55} & \ding{55} & \ding{55} & \ding{51} & \ding{51}\\
\midrule
Caltech & 90.63 & \textbf{91.13}\ppm0.12 & 90.30\ppm0.08 & \underline{90.67}\ppm0.04 & 90.66\ppm0.05 & 90.63\ppm0.14 & 89.79\ppm0.44 & 89.32\ppm 0.51\\
DTD & 43.62 & 43.97\ppm0.43 & \underline{44.66}\ppm0.33 & 44.07\ppm0.12 & 44.01\ppm0.07 & \textbf{45.19}\ppm0.28 & 46.67\ppm0.29 & \textbf{47.16}\ppm0.21\\
EuroSAT & 35.59 & 31.29\ppm0.06 & 37.26\ppm0.12 & \underline{50.60}\ppm0.36 & 50.02\ppm0.45 & \textbf{53.72}\ppm0.13 & 53.87\ppm0.31 & \textbf{60.97}\ppm0.40\\
Aircraft & 17.61 & 18.01\ppm0.21 & 18.33\ppm0.51 & 18.82\ppm0.20 & \underline{18.84}\ppm0.11 & \textbf{19.18}\ppm0.36 & 19.95\ppm0.41 & \textbf{20.31}\ppm0.14\\
Flowers & 63.70 & 63.73\ppm0.16 & 61.56\ppm0.41 & \underline{64.47}\ppm0.21 & \textbf{64.51}\ppm0.15 & 64.35\ppm0.46 & 64.04\ppm0.59 & 64.12\ppm0.84\\
Food & 76.98 & \underline{77.42}\ppm0.08 & 76.02\ppm0.19 & 77.19\ppm0.03 & 77.17\ppm0.04 & \textbf{77.46}\ppm0.02 & 78.44\ppm0.06 & \textbf{78.50}\ppm0.08\\
Pets & 79.89 & 79.96\ppm0.22 & 76.44\ppm0.06 & 80.90\ppm0.09 & \underline{81.00}\ppm0.07 & \textbf{82.35}\ppm0.11 & 82.32\ppm 0.14 & \textbf{82.91}\ppm0.25\\
Cars & \textbf{60.40} & 59.79\ppm0.18 & 59.91\ppm0.10 & \underline{60.03}\ppm0.16 & 59.94\ppm0.07 & 59.56\ppm0.24 & 59.05\ppm0.33 & 59.30\ppm0.07\\
SUN & 60.26 & \underline{60.83}\ppm0.02 & 59.98\ppm0.07 & 60.56\ppm0.02 & 60.57\ppm0.06 & \textbf{60.85}\ppm0.08 & 61.78\ppm 0.19 & \textbf{61.87}\ppm0.20\\
UCF & 60.16 & 60.18\ppm0.27 & \underline{60.54}\ppm0.17 & 60.52\ppm0.15 & 60.47\ppm0.15 & \textbf{60.94}\ppm0.24 & 62.68\ppm0.34 & \textbf{63.35}\ppm 0.17\\
\midrule
\rowcolor{blue!15}
Average & 58.88 & 58.63 & 58.50 & \underline{60.78} & 60.72 & \textbf{61.42} & 61.86 & \textbf{62.78}\\
\bottomrule
\end{tabular}}
\caption{\textbf{Accuracy of TTA methods on 10 fine-grained classification datasets.}}
\label{tab:zero_shot_suite}
\end{table*}
\begin{figure*}[t]
  \centering
  \begin{subfigure}{0.60\linewidth}
    \includegraphics[width=\linewidth]{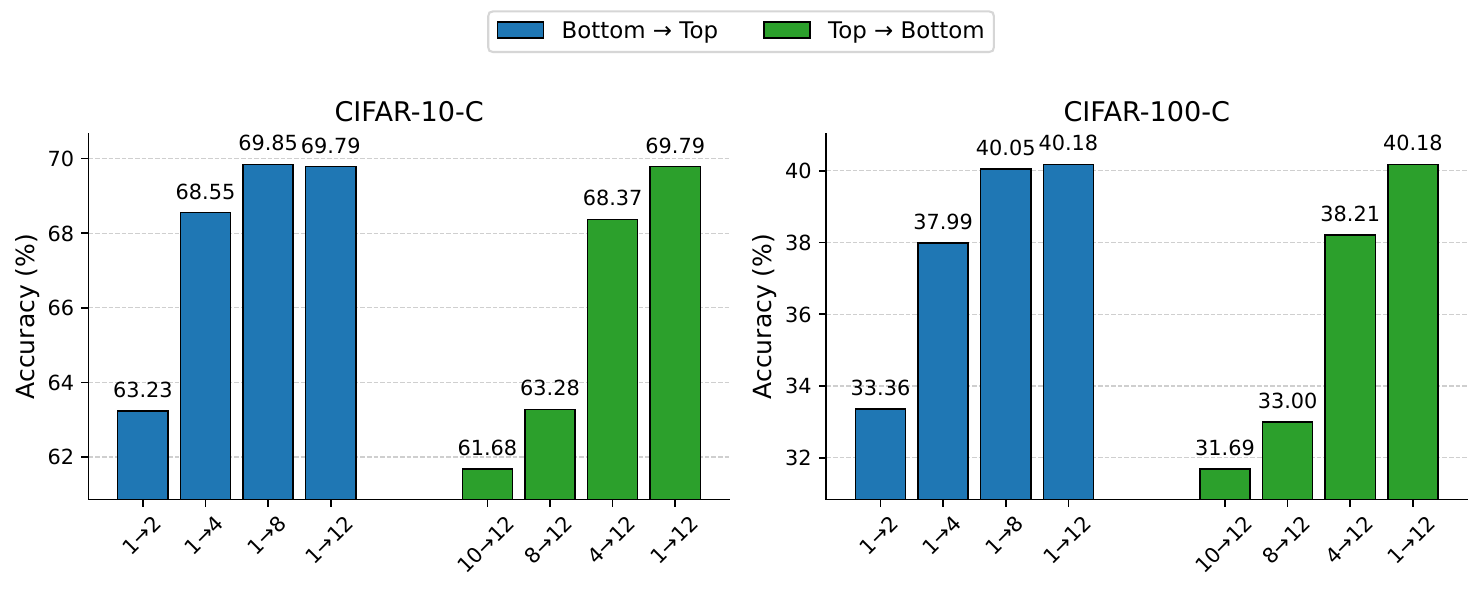}
    \caption{Selections of trainable layers $i$$\rightarrow$$j$.}
    \label{fig:lora-short-a}
  \end{subfigure}
  \hfill
  \begin{subfigure}{0.31\linewidth}
    \includegraphics[width=\linewidth]{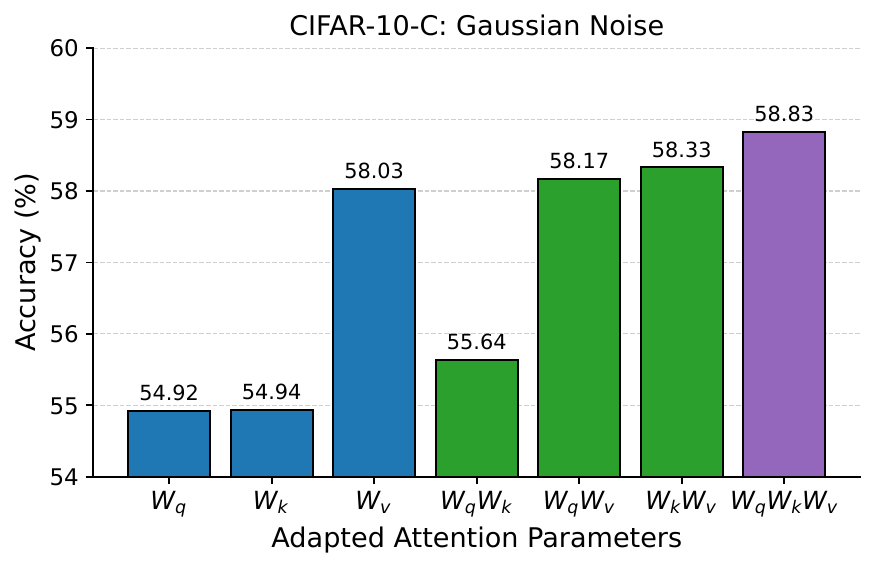}
    \caption{Attention weights adapted}
    \label{fig:lora-short-b}
  \end{subfigure}
  \caption{\textbf{Accuracy of the LoRA episodic TTA} method with different \textbf{(a)}  selections of trainable layers, and \textbf{(b)} trainable attention weight matrices of the image encoder.}
  \label{fig:lora_ablation}
\end{figure*}

%%%
\noindent \textbf{{Performance on natural images and corruptions.}} 
~\cref{tab:corruptions} shows that TTSGO consistently outperforms CLIPArTT, TENT, and the low-rank baselines on three common corruption datasets. TTSGO outperforms CLIPArTT by 1.9\% on CIFAR-10-C, 2.7\% on CIFAR-100-C, and 3.3\% on Tiny-ImageNet-C. TTSGM further improves over WATT on all aggregate corruption benchmarks while keeping a single adapted model.

%%%
\noindent \textbf{{Performance on Fine-Grained Classification Datasets.}}
~\cref{tab:zero_shot_suite} compares the performance of TTA methods on 10 fine-grained classification datasets. TTSGM achieves the largest improvement over CLIP's zero-shot baseline, with an average improvement of 3.90\%, outperforming WATT by 0.92\% on average. TENT and CLIPArTT fail to improve over zero-shot on average. \rev{TTSGM's gain over WATT is largely driven by EuroSAT (+7.1\%). Unlike other fine-grained datasets, EuroSAT's low-resolution aerial images are structurally closer to corrupted natural photographs, which may explain these gains. On datasets where the zero-shot baseline is already high (Caltech) or where fine-grained discrimination exceeds CLIP's pretraining knowledge (StanfordCars), pseudo-label noise can degrade performance below zero-shot.}
%Lowering the number of iterations or learning rate could provide some slight improvement for these methods. However, this information cannot be known at test-time when receiving new data.

%%%%%%%%%%%%%%%%%%%%%%%%%%%%%%%%
\subsection{Ablation Studies}

%%%%%%
\noindent \textbf{{Block-restricted LoRA for episodic TTA.}}
For a fair comparison with block-restricted LoRA TTA from~\cite{imam2024testtimelowrankadaptation}, we evaluate the influence of attention block-restricted LoRA for episodic TTA.  \cref{fig:lora_ablation} shows that optimizing attention blocks of early layers provides better performance than in the later layers for corruption-based datasets. This is expected as corruption mainly impacts the edges or textures of objects in images, and not semantic information. Adaptation of all layers and attention matrices leads to optimal performance for LoRA, yet it still lags behind TTSGM.

\begin{table}[h]
    \centering
    \resizebox{\columnwidth}{!}{
    \begin{tabular}{llc}
        \toprule
        Optimizer & Mask Selection & Avg. Acc. \\
        \midrule
        %\multirow{2}{*}{Sign SGD (multi-template)}
        %    & Global top-$k$ (TTSGM-glob)       & 74.93 \\
        %    & Per-tensor top-$k$ (TTSGM)        & 74.80 \\
        %\midrule
        \multirow{2}{*}{Adam (dense)}
            & -- ($LR=1e-6$)                    & 69.03 \\
            & -- ($LR=1e-5$)                    & 68.55 \\
        \midrule
        \multirow{2}{*}{Sparse Adam}
            & Per-tensor top-$k$ ($LR=1e-5$)    & 69.25 \\
            & Per-tensor top-$k$ ($LR=1e-4$)    & 72.73 \\
        \midrule
        \multirow{4}{*}{Sign Sparse SGD}
            & Random                            & 65.36 \\
            & Global top-$k$  & 73.13 \\
            & Per-tensor top-$k$, dynamic & 72.69\\
            & Per-tensor top-$k$ (TTSGO)        & 72.99 \\
        \bottomrule
    \end{tabular}}
    \caption{\textbf{Ablation of optimizer and mask selection strategies on CIFAR-10-C.} All sparse methods use $\rho=0.1\%$. Performance is compared after 10 iterations.}
    \label{tab:ablation_optimizer}
\end{table}
\begin{table}[h]
    \centering
    \resizebox{\columnwidth}{!}{
    \begin{tabular}{lccc}
        \toprule
        Method & Multi-Template & C10-C & C100-C \\
        \midrule
        WATT                       & Weight avg.         & 73.86          & 45.59 \\
        WATT + TTSGO               & Weight avg. + Mask  & 73.88          & 46.29 \\
        \midrule
        TTSGM (no gradient merging)                   & Mask only           & 73.48          & 45.02 \\
        %TTSGO + Weight Averaging   & Weight avg.         & 75.44          & 46.74 \\%74.58
        TTSGM                      & Mask + Sign         & 74.80 & 46.85 \\
        \bottomrule
    \end{tabular}}
    \caption{\textbf{Ablation of multi-template components on CIFAR-10-C and CIFAR-100-C.} WATT uses a dense update rule whereas methods based on TTSGO or TTSGM use per-tensor top-$k$ mask selection with $\rho=0.1\%$.}
    \label{tab:ablation_multitemplate}
\end{table}

%%%%%
%\noindent \textbf{{Impact of TTSGM components.}}
%We perform an ablation of TTSGM components to assess the impact of components such as sparse optimization (Spar) vs. LayerNorm Tuning, dynamic (Dyn) vs. static sparse mask selection, sign updates (Sign), and pseudo-labels (PL) vs. entropy minimization. Our experiments on CIFAR-10/100 corruptions in \cref{tab:TTSGM_ablation} show that the sign mechanism is effective with sparse gradients. The addition of a dynamic sparsity mask recomputed at each iteration does not provide a substantial gain in performance and increases the time complexity of the proposed method. We also perform an ablation of merging methods used to compute the sparse mask and update direction in~\cref{tab:ablation_merging}. These merging methods are detailed in \Supp. Voting and Mean-based strategies seem to have similar performance and outperform approaches based on variance, intersection and union.
\noindent \textbf{Impact of TTSGM Components.}
\rev{\Cref{tab:ablation_optimizer} ablates the optimizer and mask selection strategy used in TTSGO. Random mask selection confirms that performance gains stem from gradient-magnitude-based selection, not sparsity alone. Global and per-tensor top-$k$ selection perform nearly identically, and per-tensor selection is preferred since it requires less computations and avoids concentrating the entire update budget within a single parameter block. \Cref{tab:ablation_multitemplate} then ablates the multi-template components of TTSGM. Replacing WATT's dense update with a sparse signed update (WATT+TTSGO) yields a noticeable gain on CIFAR-100-C, suggesting sparse signed updates are more beneficial on harder benchmarks where pseudo-label noise is more prevalent. 
TTSGM without gradient merging uses multiple templates to build the sparse mask but computes the update direction from a single template’s gradient sign. Full TTSGM, which additionally aggregates the sign across templates, outperforms both WATT+TTSGO and the no-merging variant, confirming that resolving template disagreements at the gradient level provides a more reliable update direction while requiring only a single model copy.} 
% TTSGM outperforms WATT and WATT+TTSGO on both datasets, suggesting that resolving template disagreements at the gradient level before each update is more effective than WATT's weight averaging, while requiring only a single model copy. Adding gradient merging (TTSGM) further improves over the no-merging variant, confirming that aggregating the sign across templates provides a more reliable update direction than any single template alone.} 
%TTSGO+WA outperforms TTSGM on C10-C (75.44% vs 74.80%) while performing comparably on C100-C, suggesting that weight averaging and gradient merging are complementary strategies, though TTSGM achieves competitive performance without the overhead of maintaining and adapting $T$ separate model states simultaneously.

%\input{tables/TTSGM_ablation} 

\begin{figure}
    \centering
    \includegraphics[width=0.9\linewidth]{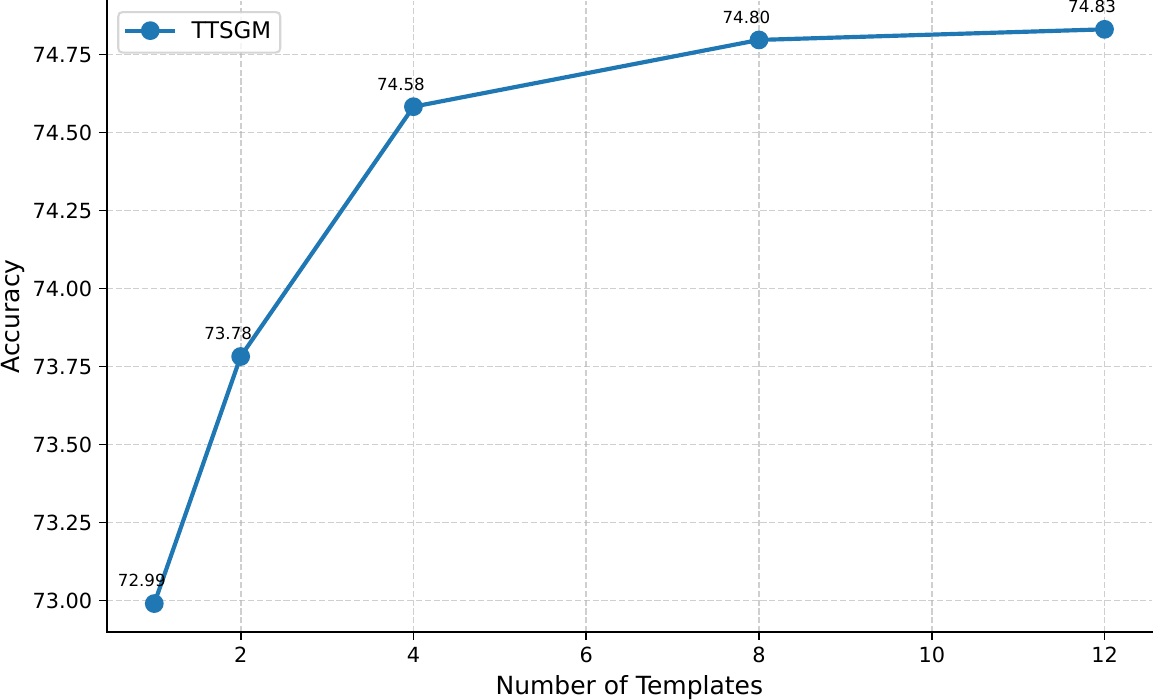}
    \caption{\textbf{Ablation of number of templates used for TTSGM.}}
    \label{fig:template_ablation}
\end{figure}

%%%%%%
\noindent \textbf{Impact of number of templates.}
~\Cref{fig:template_ablation} reports accuracy versus the number of templates used for gradient merging. Performance improves from 72.99\% at $P=1$ to 74.80\% at $P=8$. \rev{Gains are largest for the first few templates and performance plateaus beyond $P=8$, indicating that 8 templates provide a sufficient consensus for reliable mask selection and sign aggregation.} 

%%%
\noindent \textbf{Impact of Batch Size.}
\Cref{tab:batch_size} reports accuracy across varying batch sizes for TTSGM, WATT, and single-template baselines. \rev{Since all methods are transductive, a single test image ($B=1$) provides no batch diversity for adaptation; the gain observed at this batch size for TTSGM and WATT comes from averaging text embeddings across templates at inference time.} For larger batch sizes, TTSGM consistently outperforms all baselines, with the largest margin at smaller batches, confirming that multi-template gradient aggregation is most beneficial when fewer samples are available per adaptation step.

\begin{figure}
    \centering
    \includegraphics[width=0.85\linewidth]{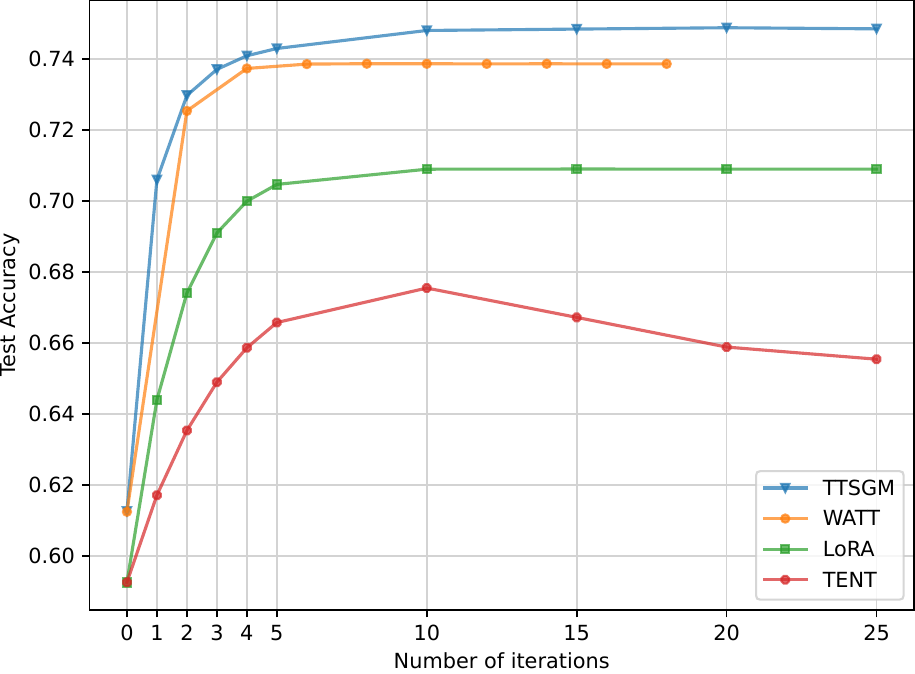}
    \caption{\textbf{Evolution of accuracy during adaptation on CIFAR-10 corruptions.}}
    \label{fig:adaptation_curves}
\end{figure}

%%%%%%
\noindent \textbf{{Performance evolution during adaptation.}}
\rev{\Cref{fig:adaptation_curves} reports full episodic TTA curves for different methods. Our approach outperforms prior methods across all iteration counts. Moreover, its performance remains stable throughout adaptation, unlike TENT which degrades sharply.}

\begin{table}[t]
\centering
    \resizebox{\linewidth}{!}{
    \begin{tabular}{l|ccccc|c}
    \toprule
      Batch size & 1 & 16 & 32 & 64 & 128 & \# Templates \\
    \midrule
    CLIPArTT & 59.26 & 64.77 &  \textbf{67.72} & 69.86 &  71.11 & 1\\
    \textbf{TTSGO} & 59.26 & \textbf{64.81} & 67.46 & \textbf{70.48} & \textbf{72.99} & 1\\
    \midrule
    WATT & 61.26 & 65.66 & 68.34 & 71.21 & 73.86 & 8\\
    \textbf{TTSGM} & 61.26 & \textbf{68.03} & \textbf{70.60} & \textbf{72.92} & \textbf{74.80} & 8\\
    \bottomrule
    \end{tabular}}
    \caption{\textbf{Accuracy of TTA methods on CIFAR-10-C with different batch sizes.}}
    \label{tab:batch_size}
\end{table}
%%%%%%%%%%
\section{Conclusion}

In this work, we introduce TTSGM, a test-time adaptation method that aggregates gradients across multiple text templates to select a sparse, data-driven subset of important parameters and resolve disagreements in update direction. By relying only on gradient sign rather than magnitude at the moment of the update, TTSGM mitigates the effect of noisy pseudo-labels while reducing memory overhead, requiring no additional trainable parameters. This design is motivated by our analysis showing that gradient signs become increasingly reliable as sparsification increases. Our experiments on corruption benchmarks (CIFAR-10-C, CIFAR-100-C, and TinyImageNet-C) and fine-grained classification datasets show that TTSGM outperforms SoTA approaches across benchmarks and backbones. %Evaluation on multiple distribution-shift benchmarks showcases the advantages of our approach compared to previous works. 
%, offering increased performance and stability while remaining lightweight.
%Future work should focus on developing principled approaches for unsupervised model selection in TTA. Identifying reliable stopping or model selection criteria without access to labeled validation data remains a key challenge for making TTA methods practical for real-life applications. Our study highlights opportunities for enhancing TTA through parameter-efficient methodologies, enabling deeper and more data-driven adaptation without incurring substantial computational overhead. Further efforts could aim to reduce the computational and memory footprint of these methods, enabling more efficient deployment of TTA in resource-constrained scenarios

%\noindent\textbf{Supplementary materials.}
%Includes additional .. 
\noindent\textbf{Supplementary materials.}
Include implementation details, additional ablations and analyses of TTSGM, and results with additional visual backbones.
%%%

\newpage
\noindent\textbf{Acknowledgments.}
This work was supported in part by the Natural Sciences and Engineering Research Council of Canada, and the Fonds de recherche du Qu\'ebec (FRQ), Nature et technologies. The experiments used computing resources provided by the Digital Research Alliance of Canada.  
%(formerly Compute Canada). 
%N. Mrabah acknowledges a B3 postdoctoral fellowship from the Fonds de recherche du Qu\'ebec (FRQ), Nature et technologies. 
%(award~2011136; \href{https://doi.org/10.69777/2011136}{doi:10.69777/2011136}).

{
    \small
    \bibliographystyle{ieeenat_fullname}
    \bibliography{main}
}

\clearpage
\appendix
\twocolumn[{
    \begin{center}
        \vspace*{2em}
        {\Large \textbf{Sparse Gradient Merging for Test-Time Adaptation of Vision-Language Models}}\\[0.5em]
        {\Large \textbf{Supplementary Material}}\\[2em]
    \end{center}
}]
% \begingroup
% \let\clearpage\relax
% \let\newpage\relax
% \let\contentsname\relax
% \maketitle

% \vspace{-0.5cm}

% \makeatletter
% \let\origcontentsline\contentsline
% \def\contentsline#1#2#3#4{%
%   \ifnum\pdfstrcmp{#1}{title}=0
%   \else
%     \ifnum\pdfstrcmp{#1}{author}=0
%     \else
%       \origcontentsline{#1}{#2}{#3}{#4}%
%     \fi
%   \fi
% }
% \noindent\textbf{}\par\vspace{0.3em}
% \tableofcontents
% \makeatother
% \endgroup

\section{Implementation Details}
\label{supp:implementation}
We re-use existing implementations or re-implement all methods and run them under the same conditions for fairness in the comparison. Experiments are run on a single NVIDIA RTX A6000 48GB GPU. All experiments are averaged over 3 random runs. 

\Cref{tab:templates} lists the $P=8$ text templates used for multi-template gradient merging in TTSGM. These templates are used both for TTSGM and WATT. Templates 9 to 12 are used for the ablation of number of templates. Each template is instantiated for every class by substituting the class name into the placeholder, producing the per-template text embeddings used to compute $g_{1,t}, \ldots, g_{P,t}$ in the notation of the main paper.
\begin{table}[h]
    \centering
    \begin{tabular}{cl}
        \toprule
        \textbf{\#} & \textbf{Template} \\
        \midrule
        1 & ``a photo of a \{\}'' \\
        2 & ``itap of a \{\}'' \\
        3 & ``a bad photo of the \{\}.'' \\
        4 & ``a origami \{\}.'' \\
        5 & ``a photo of the large \{\}.'' \\
        6 & ``a \{\} in a video game.'' \\
        7 & ``art of the \{\}.'' \\
        8 & ``a photo of the small \{\}.'' \\
        \midrule
        9 & ``a cartoon \{\}.'' \\
        10 & ``a drawing of the \{\}.'' \\
        11 & ``a low resolution photo of the \{\}.'' \\
        12 & ``a photo of a dirty \{\}.'' \\
        \bottomrule
    \end{tabular}
    \caption{\textbf{Text templates used for multi-template gradient merging in TTSGM}. The placeholder \texttt{\{\}} is replaced by the class name.}
    \label{tab:templates}
\end{table}

The complete TTSGM adaptation procedure is given in Algorithm~1 of the main paper. The algorithm of the single template variant TTSGO is given in ~\cref{alg:ttsgo}.

\begin{algorithm}[t]
\caption{TTSGO batch adaptation}
\label{alg:ttsgo}
\footnotesize
\begin{algorithmic}[1]
\Require Pretrained CLIP weights $(\Theta_0,\Psi)$, batch $\mathcal B=\{x_i\}_{i=1}^{B}$, single template $\pi_1$, steps $T$, learning rate $\eta$, selected density $\rho$, blocks $\{\mathcal I_r\}_{r=1}^{R}$
\Ensure Predictions $\{\hat y_i\}_{i=1}^{B}$ for $\mathcal B$
\State Set $\Theta\leftarrow\Theta_0$ and $k_r\leftarrow\max\{1,\lfloor\rho |\mathcal I_r|\rfloor\}$ for each block $r$
\For{$t=0$ \textbf{to} $T-1$}
    \State Build $\mathbf Q_{1,t}$ and $\mathcal L_{1,t}(\Theta;\mathcal B)$ using Eqs.~(7)--(10)
    \State $\mathbf g_{1,t}\leftarrow\nabla_{\Theta}\mathcal L_{1,t}(\Theta;\mathcal B)$
    \For{$r=1$ \textbf{to} $R$}
        \State $\hat{\mathbf g}^{(r)}_{1,t}\leftarrow\mathbf g^{(r)}_{1,t}/(\|\mathbf g^{(r)}_{1,t}\|_2+\epsilon)$
    \EndFor
    \State $\mathbf v_t\leftarrow|\hat{\mathbf g}_{1,t}|$ and $\bar{\mathbf g}_t\leftarrow\hat{\mathbf g}_{1,t}$
    \If{$t=0$}
        \For{$r=1$ \textbf{to} $R$}
            \State $S_{0,r}\leftarrow\operatorname{Top}_{k_r}((\mathbf v_0)_{\mathcal I_r})$
        \EndFor
        \State Construct $\mathbf m$ by setting $(\mathbf m)_a\leftarrow\mathbbm 1\{a\in\cup_{r=1}^{R}S_{0,r}\}$ for all coordinates $a$
    \EndIf
    \State $\mathbf s_t\leftarrow\mathbf m\odot\operatorname{sgn}(\bar{\mathbf g}_t)$
    \State $\Theta\leftarrow\Theta-\eta \mathbf s_t$
\EndFor
\State $\hat y_i\leftarrow\arg\max_{j\in\mathcal Y}p_{\Theta}(y=j\mid x_i)$ for $i=1,\ldots,B$ using Eq.~4
\State Discard adapted $\Theta$ and restore $\Theta_0$ before the next batch
\end{algorithmic}
\end{algorithm}

\section{Gradient normalization for sparse gradient merging.}
 \begin{figure*}[h]
  \centering
  \begin{subfigure}{0.49\linewidth}
    \includegraphics[width=\linewidth]{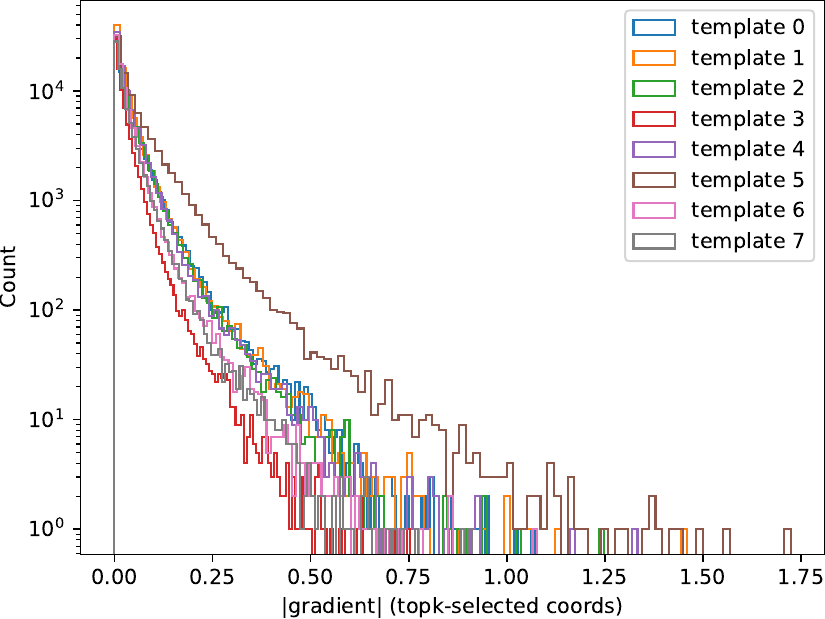}
    \caption{Without gradient normalization}
    \label{fig:grad_magnitude-a}
  \end{subfigure}
  \hfill
  \begin{subfigure}{0.49\linewidth}
    \includegraphics[width=\linewidth]{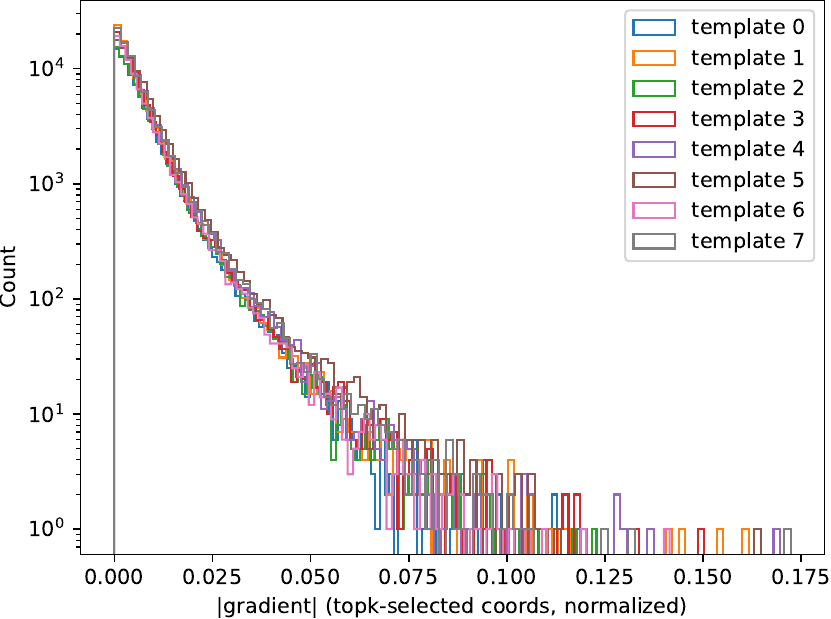}
    \caption{With gradient normalization}
    \label{fig:grad_magnitude-b}
  \end{subfigure}
  \caption{\textbf{Gradient magnitude distribution at top-$k$ selected coordinates across 8 templates.} Before (left) and after (right) per-tensor $\ell_2$ normalization.}
  \label{fig:grad_magnitude}
\end{figure*}
\Cref{fig:grad_magnitude} shows the distribution of gradient magnitudes at the top-$k$ selected coordinates across all 8 templates, before and after per-tensor $\ell_2$ normalization. Without normalization, templates exhibit substantially different magnitude distributions, with some templates producing gradients several times larger than others. If aggregated directly, high-magnitude templates would dominate both the mask importance scores and the mean-sign computation, effectively reducing the multi-template merging to a single-template update driven by the most active template. After per-tensor normalization, the distributions align onto a common support, ensuring each template contributes equally to the aggregated signal regardless of its raw gradient scale. We therefore normalize each template's gradient independently per parameter tensor before aggregation.

% \section{Ablations}
% \label{supp:ablations}
%%%%%%
\section{Sensitivity to hyperparameters.}
\begin{figure}[h]
    \centering
    \includegraphics[width=0.7\linewidth]{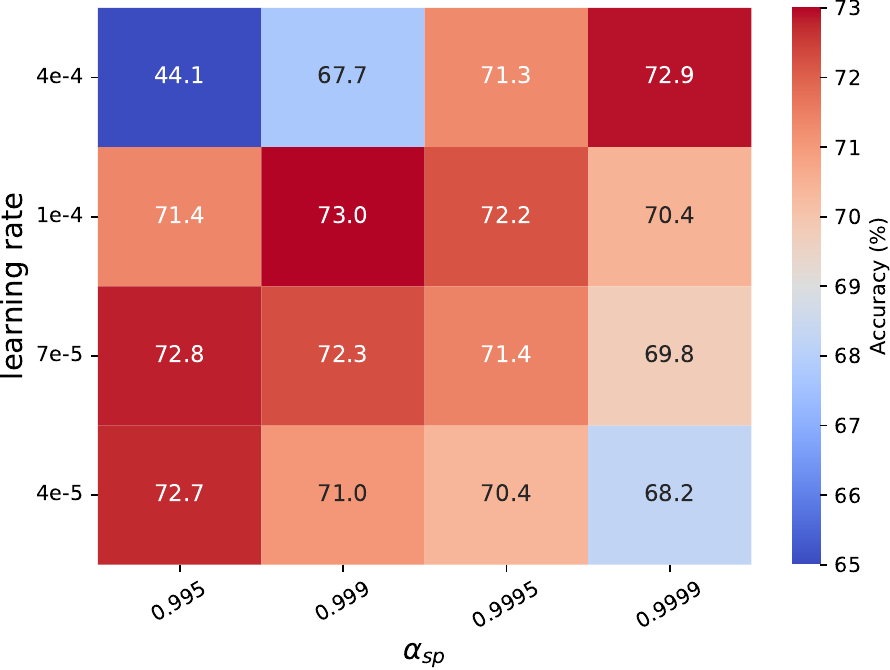}
    \caption{\textbf{Accuracy of TTSGO on CIFAR-10-C for different learning rates and sparsity ratios $\alpha_{\mathrm{sp}}$}. Performance is compared after 10 iterations. The nominal selected density is $\rho=1-\alpha_{\mathrm{sp}}$.}
    \label{fig:sensitivity}
\end{figure}

We evaluate the sensitivity of our method to its hyperparameters in~\cref{fig:sensitivity}. We vary the learning rate and the sparsity ratio $\alpha_{\mathrm{sp}}$ over all 15 corruptions from CIFAR-10-C. Larger $\alpha_{\mathrm{sp}}$ values correspond to smaller selected densities $\rho=1-\alpha_{\mathrm{sp}}$. As the selected density decreases, a smaller learning rate is preferred. High selected density combined with a high learning rate degrades performance, likely because adaptation over-writes useful pretrained knowledge.

\section{Ablation of merging strategies}
 We perform an ablation of merging methods used to compute the sparse mask and update direction in~\cref{tab:ablation_merging}. These merging methods are detailed in~\cref{tab:merging_descr}. Voting and Mean-based strategies seem to have similar performance and outperform approaches based on variance, intersection and union.
\begin{table}[h]
    \centering
    \resizebox{0.9\columnwidth}{!}{
    \begin{tabular}{l|cc}
        \toprule
        Mask / Update Direction & Vote Sign & Mean Sign \\
        \midrule
        Mean         & 74.75 & 74.78 \\
        Mean Abs     & 74.72 & \textbf{74.80} \\
        Variance     & 73.94 & 74.12 \\
        Vote         & 74.73 & 74.78 \\
        Intersection & 74.04 & 74.16 \\
        Union        & 74.28 & 74.38 \\
        \bottomrule
    \end{tabular}}
    \caption{\textbf{Ablation of multi-template merging mask and update mechanisms used for TTSGM.} We report the average accuracy on CIFAR-10 corruptions with 3 random runs.}
    \label{tab:ablation_merging}
\end{table}

\begin{table}[h]
    \centering
    \resizebox{0.9\linewidth}{!}{\begin{tabular}{llc}
        \toprule
        \textbf{Type} & \textbf{Method} & \textbf{Formula} \\
        \midrule
        \multirow{6}{*}{Mask}
            & Mean         & $\text{top}_k\!\left(\left|\frac{1}{P}\sum_{t=1}^{P} \hat{\mathbf{g}}_t\right|\right)$ \\[4pt]
            & Mean Abs     & $\text{top}_k\!\left(\frac{1}{P}\sum_{t=1}^{P} |\hat{\mathbf{g}}_t|\right)$ \\[4pt]
            & Variance     & $\text{top}_k\!\left(\operatorname{Var}_t(\hat{\mathbf{g}}_t)\right)$ \\[4pt]
            & Vote         & $\text{top}_k(\mathbf{v})$ \\[4pt]
            & Intersection & $\{j : v_j = P\}$, fallback $\text{top}_k(\mathbf{v})$ \\[4pt]
            & Union        & $\{j : v_j > 0\}_{:k}$\\
        \midrule
        \multirow{2}{*}{Direction}
            & Vote Sign & $\operatorname{sign}\!\left(\sum_{t=1}^{P} \operatorname{sign}(\hat{\mathbf{g}}_t)\right)$ \\[4pt]
            & Mean Sign & $\operatorname{sign}\!\left(\frac{1}{P}\sum_{t=1}^{P} \hat{\mathbf{g}}_t\right)$ \\
        \bottomrule
    \end{tabular}
    }
    \caption{\textbf{Mask and update-direction aggregation methods.} $\hat{\mathbf{g}}_t$ denotes the normalized gradient for template $t$, $P$ the number of templates, $k$ the number of selected parameters, and $\mathbf{v} \in \{0, ..., P\}^d$ the per-coordinate vote count under top-$k$ template nomination.}
    \label{tab:merging_descr}
\end{table}

%\noindent \textbf{Minimal controls}
%\input{tables/cifar10_random_vs_topk}
% Algorithm moved to the main paper; see Algorithm~1.
%\input{tables/cifar10_sparse_adam}
%\input{tables/gradient_merging_ablation}

%%
\section{Compute and memory consumption.}
\Cref{tab:memory} compares the optimizer memory footprint and computational cost of TTA methods applied to the CLIP visual encoder (ViT-B/32, float16). Unlike low-rank approaches that constrain updates to a fixed subspace, sparse methods dynamically adjust a minimal subset of parameters, which translates directly to a more favorable optimizer state footprint: TTSGM and TTSGO store only the sparse mask indices, incurring negligible optimizer state overhead compared to Adam-based methods which require first and second moment buffers for every trainable parameter. The main memory overhead of TTSGM relative to normalization-based methods comes from the gradient allocation, which is an inherent cost of adapting beyond normalization layers and is shared with LoRA-based approaches. In terms of compute, TTSGM and WATT incur comparable costs per iteration since both perform multiple forward and backward passes per step, one per text template. TTSGO achieves a comparable compute cost to CLIPArTT despite updating a much larger and more flexible set of visual encoder parameters, demonstrating that sparse signed updates provide a cost-effective path to deeper adaptation
\begin{table*}[h]
    \centering
    \resizebox{\textwidth}{!}{
    \begin{tabular}{l|cc|cc|cc|c|c|c}
        \toprule
        \multirow{2}{*}{\textbf{Method}}
            & \multicolumn{2}{c|}{\textbf{Weights}}
            & \multicolumn{2}{c|}{\textbf{Gradients}}
            & \multicolumn{2}{c|}{\textbf{Opt. States}}
            & \multirow{2}{*}{\textbf{\#Trainable}}
            & \multirow{2}{*}{\textbf{Total Opt. Mem. (MB)}} & \multirow{2}{*}{\textbf{GFLOPs/iter}} \\
            & \#Vars & MB & \#Vars & MB & \#Vars & MB & & & \\
        \midrule
        Adam (Full fine-tuning)  & 151,277,313 & 353.44MB & 151,277,313 & 353.44MB & 175,698,587 & 351.71MB & 151,277,313 & 1,058.59MB & 6,004.93\\
        TENT & 151,277,313 & 353.44MB & 39,936 & 0.16MB & 79,924 & 0.32MB & 39,936 & 353.92MB & 2205.43\\
        CLIPArTT & 151,277,313 & 353.44MB & 39,936 & 0.16MB & 79,924 & 0.32MB & 39,936 & 353.92MB & 4,086.42\\
        LoRA ($r=32$)          & 156,585,729 & 365.84MB & 5,308,416 & 21.23MB & 10,616,976 & 42.47MB & 5,308,416 & 429.54MB & 5,439.68\\
        TTSGO ($\rho=0.1\%$)  & 151,277,313 & 353.44MB & 84,934,656 & 169.87MB & 84,912 & 0.68MB & 84,912 & 523.99MB & 4,387.50\\    
        \midrule
        WATT  & 151,277,313 & 353.44MB & 39,936 & 0.16MB & 79,924 & 0.32MB & 39,936 & 353.92MB & 26,584.03\\
        TTSGM ($\rho=0.1\%$)  & 151,277,313 & 353.44MB & 84,934,656 & 169.87MB & 84,912 & 0.68MB & 84,912 & 523.99MB & 26,159.98\\
        \bottomrule
    \end{tabular}}
    \caption{\textbf{Memory footprint and computational cost of TTA methods (ViT-B/32, float16).} Optimizer states for TTSGO and TTSGM consist solely of the sparse mask indices (int64, 8 bytes/index). GFLOPs are reported per adaptation iteration. $\rho$ denotes the density ratio. For fair comparison with WATT, we consider that it performs 10 iterations when $L=2$ and $M=5$.}
    \label{tab:memory}
\end{table*}

\section{Performance with different backbones.} We evaluate the performance of our method with different visual backbones. We show performance on CIFAR corruptions with ViT-B/16 in \cref{tab:cifar10_vit_b_16} and \cref{tab:cifar100_vit_b_16}, and with ViT-L/14 in \cref{tab:cifar10_vit_l_14} and \cref{tab:cifar100_vit_l_14}. These evaluations demonstrate that our method outperforms previous methods across multiple visual backbones. \cref{tab:zero_shot_suite_vit_b_16} and \cref{tab:zero_shot_suite_vit_l_14} show evaluation on the 10 fine-grained classification datasets with the ViT-B/16 and ViT-L-14 visual encoders. 

\begin{table*}[!h]
    \centering
    \resizebox{0.7\textwidth}{!}{
    \begin{tabular}{l|ccccc|cc}
    \toprule
     & CLIP & TENT & CLIPArTT & LoRA & \textbf{TTSGO} & WATT &\textbf{TTSGM}\\
     Multi-Template & \ding{55} & \ding{55} & \ding{55} & \ding{55} & \ding{55} & \ding{51} & \ding{51}\\
    \midrule
    gaussian noise & 37.84 & 31.07\ppm0.10 & 60.34\ppm0.27 & 63.71\ppm0.17 & 64.17\ppm0.28 & \underline{65.48} & \textbf{66.35}\ppm0.08\\
    shot noise & 41.14 & 40.50\ppm0.34 & 64.71\ppm0.10 & 67.46\ppm0.37 & 67.96\ppm0.44 & \underline{68.40} & \textbf{69.39}\ppm0.14\\
    impulse noise & 51.74 & 58.00\ppm0.01 & 67.55\ppm0.10 & 66.96\ppm0.22 & \underline{70.92}\ppm0.47 & 70.18 & \textbf{73.90}\ppm0.14\\
    defocus blur & 70.09 & 77.44\ppm0.15 & 78.53\ppm0.07 & 77.19\ppm0.03 & \underline{80.30}\ppm0.10 & 79.84 & \textbf{81.90}\ppm0.29\\
    glass blur & 42.22 & 47.49\ppm0.43 & 57.35\ppm0.12 & 60.75\ppm0.25 & \underline{61.95}\ppm0.25 & 61.06 & \textbf{64.40}\ppm0.37\\
    motion blur & 65.81 & 75.78\ppm0.23 & 76.29\ppm0.27 & 75.80\ppm0.19 & \underline{79.50}\ppm0.11 & 78.96 & \textbf{81.27}\ppm0.09\\
    zoom blur & 72.51 & 79.60\ppm0.13 & 79.08\ppm0.26 & 78.18\ppm0.09 & \underline{81.37}\ppm0.19 & 80.99 & \textbf{83.11}\ppm0.23\\
    snow & 73.27 & 81.74\ppm0.31 & 81.22\ppm0.16 & 78.69\ppm0.07 & 81.37\ppm0.19 & \underline{82.47} & \textbf{83.64}\ppm0.08\\
    frost & 76.60 & 83.12\ppm0.21 & 81.26\ppm0.28 & 81.14\ppm0.08 & 83.03\ppm0.08 & \underline{83.43} & \textbf{84.41}\ppm0.06\\
    fog & 68.39 & 80.70\ppm0.31 & 78.25\ppm0.10 & 79.09\ppm0.17 & 81.53\ppm0.30 & \underline{82.02} & \textbf{83.38}\ppm0.07\\
    brightness & 83.43 & \underline{89.81}\ppm0.09 & 88.56\ppm0.13 & 86.27\ppm0.09 & 89.20\ppm0.12 & 89.03 & \textbf{90.64}\ppm0.12\\
    contrast & 61.96 & 79.22\ppm0.18 & 74.81\ppm0.24 & 81.10\ppm0.26 & 83.26\ppm0.31 & \underline{83.53} & \textbf{85.81}\ppm0.13\\
    elastic transform & 53.16 & 62.14\ppm0.21 & 69.27\ppm0.16 & 67.68\ppm0.04 & 70.12\ppm0.22 & \underline{70.34} & \textbf{73.11}\ppm0.16\\
    pixelate & 48.43 & 67.27\ppm0.14 & 71.43\ppm0.35 & 74.82\ppm0.33 & 74.99\ppm0.22 & \underline{75.37} & \textbf{76.91}\ppm0.09\\
    jpeg compression & 56.08 & 65.34\ppm0.13 & 66.81\ppm0.16 & 67.24\ppm0.19 & 67.81\ppm0.20 & \underline{69.39} & \textbf{69.41}\ppm0.07\\
    \midrule
    \rowcolor{blue!15}
    Average & 60.18 & 67.95 & 73.03 & 73.74 & 75.83 & \underline{76.03} & \textbf{77.84}\\
    \bottomrule
    \end{tabular}}
    \caption{\textbf{Accuracy of TTA methods on CIFAR-10-C with ViT-B/16 visual encoder.} Performance is compared after 10 iterations.}
    \label{tab:cifar10_vit_b_16}
\end{table*}
\begin{table*}[!h]
    \centering
    \resizebox{0.7\textwidth}{!}{
    \begin{tabular}{l|ccccc|cc}
    \toprule
     & CLIP & TENT & CLIPArTT & LoRA & \textbf{TTSGO} & WATT &\textbf{TTSGM}\\
     Multi-Template & \ding{55} & \ding{55} & \ding{55} & \ding{55} & \ding{55} & \ding{51} & \ding{51}\\
    \midrule
    gaussian noise & 15.83 & 12.42\ppm0.24 & 28.70\ppm0.19 & 31.74\ppm0.23 & 32.91\ppm0.46 & \textbf{35.54}\ppm0.08 & \underline{34.99}\ppm0.18\\
    shot noise & 17.52 & 15.40\ppm0.21 & 31.24\ppm0.08 & 33.87\ppm0.07 & 34.83\ppm0.36 & \textbf{37.91}\ppm0.21 & \underline{37.36}\ppm0.01\\
    impulse noise & 21.33 & 13.06\ppm0.20 & 39.51\ppm0.14 & 42.46\ppm0.08 & 43.12\ppm0.13 & \underline{44.70}\ppm0.08 & \textbf{46.00}\ppm0.24\\
    defocus blur & 40.03 & 50.29\ppm0.26 & 51.42\ppm0.16 & 51.08\ppm0.13 & 53.26\ppm0.13 & \underline{53.53}\ppm0.17 & \textbf{55.17}\ppm0.21\\
    glass blur & 13.44 & 4.74\ppm0.05 & 28.37\ppm0.19 & 31.92\ppm0.24 & 31.48\ppm0.34 & \underline{33.36}\ppm0.24 & \textbf{34.50}\ppm0.29\\
    motion blur & 39.77 & 49.94\ppm0.13 & 50.74\ppm0.16 & 50.38\ppm0.12 & 52.30\ppm0.05 & \underline{52.81}\ppm0.36 & \textbf{54.25}\ppm0.16\\
    zoom blur & 45.43 & 54.58\ppm0.13 & 56.31\ppm0.12 & 54.78\ppm0.07 & 56.82\ppm0.20 & \underline{57.30}\ppm0.17 & \textbf{58.60}\ppm0.26\\
    snow & 42.75 & 52.22\ppm0.10 & 54.29\ppm0.12 & 53.49\ppm0.13 & 54.95\ppm0.12 & \underline{56.66}\ppm0.11 & \textbf{56.77}\ppm0.06\\
    frost & 45.31 & 51.38\ppm0.31 & 53.51\ppm0.20 & 53.73\ppm0.11 & 55.04\ppm0.23 & \underline{56.52}\ppm0.14 & \textbf{57.39}\ppm0.14\\
    fog & 38.94 & 50.53\ppm0.10 & 51.26\ppm0.09 & 50.60\ppm0.11 & 52.02\ppm0.11 & \underline{53.76}\ppm0.19 & \textbf{54.74}\ppm0.23\\
    brightness & 52.55 & 64.04\ppm0.07 & 64.92\ppm0.20 & 62.83\ppm0.05 & 65.39\ppm0.08 & \underline{66.48}\ppm0.39 & \textbf{67.51}\ppm0.11\\
    contrast & 33.32 & 48.15\ppm0.11 & 49.80\ppm0.05 & 50.74\ppm0.07 & 53.62\ppm0.16 & \underline{54.74}\ppm0.09 & \textbf{57.77}\ppm0.07\\
    elastic transform & 24.28 & 33.32\ppm0.12 & 37.69\ppm0.31 & 38.15\ppm0.20 & 39.02\ppm0.10 & \underline{40.46}\ppm0.07 & \textbf{41.88}\ppm0.21\\
    pixelate & 21.84 & 36.05\ppm0.19 & 41.34\ppm0.17 & 43.60\ppm0.03 & 43.78\ppm0.40 & \underline{46.80}\ppm0.20 & \textbf{47.24}\ppm0.23\\
    jpeg compression & 27.19 & 30.53\ppm0.20 & 39.94\ppm0.15 & 39.99\ppm0.06 & 40.55\ppm0.29 & \underline{42.29}\ppm0.09 & \textbf{42.31}\ppm0.17\\
    \midrule
    \rowcolor{blue!15}
    Average & 31.97 & 37.78 & 45.27 & 45.96 & 47.27 & \underline{48.86} & \textbf{49.77}\\
    \bottomrule
    \end{tabular}}
    \caption{\textbf{Accuracy of TTA methods on CIFAR-100-C with ViT-B/16 visual encoder.} Performance is compared after 10 iterations.}
    \label{tab:cifar100_vit_b_16}
\end{table*}
\begin{table*}[h]
    \centering
    \resizebox{0.7\linewidth}{!}{
    \begin{tabular}{l|cccc|cc}
    \toprule
     & CLIP & TENT & CLIPArTT & \textbf{TTSGO} & WATT & \textbf{TTSGM}\\
     Multi-Template & \ding{55} & \ding{55} & \ding{55} & \ding{55} & \ding{51} & \ding{51}\\
    \midrule
    gaussian noise    & 64.60 & 71.15\ppm0.08 & 71.31\ppm0.13 & 76.85\ppm0.02 & \underline{76.93}\ppm0.14 & \textbf{77.78}\ppm0.08\\
    shot noise        & 67.71 & 74.72\ppm0.17 & 73.44\ppm0.06 & 78.49\ppm0.03 & \underline{78.77}\ppm0.11 & \textbf{80.07}\ppm0.04\\
    impulse noise     & 78.13 & 81.62\ppm0.11 & 80.80\ppm0.10 & 81.91\ppm0.14 & \underline{83.16}\ppm0.14 & \textbf{84.19}\ppm0.07\\
    defocus blur      & 80.69 & 84.92\ppm0.04 & 83.22\ppm0.18 & 84.87\ppm0.12 & \underline{85.63}\ppm0.16 & \textbf{87.15}\ppm0.10\\
    glass blur        & 50.29 & 61.82\ppm0.13 & 64.96\ppm0.09 & 69.28\ppm0.12 & \underline{69.95}\ppm0.10 & \textbf{72.11}\ppm0.40\\
    motion blur       & 80.72 & 84.08\ppm0.05 & 82.22\ppm0.10 & 83.76\ppm0.16 & \underline{84.71}\ppm0.30 & \textbf{85.85}\ppm0.19\\
    zoom blur         & 82.86 & 86.20\ppm0.06 & 84.43\ppm0.02 & 86.00\ppm0.04 & \underline{87.31}\ppm0.23 & \textbf{88.27}\ppm0.17\\
    snow              & 83.08 & 87.57\ppm0.04 & 85.57\ppm0.21 & 86.64\ppm0.18 & \underline{87.58}\ppm0.12 & \textbf{88.19}\ppm0.09\\
    frost             & 84.92 & 88.19\ppm0.17 & 85.60\ppm0.17 & 87.49\ppm0.05 & \underline{88.48}\ppm0.04 & \textbf{88.91}\ppm0.05\\
    fog               & 78.49 & 83.47\ppm0.04 & 80.06\ppm0.05 & 83.36\ppm0.28 & \underline{84.69}\ppm0.25 & \textbf{86.39}\ppm0.02\\
    brightness        & 91.69 & \underline{93.88}\ppm0.07 & 92.53\ppm0.16 & 92.95\ppm0.03 & 93.53\ppm0.04 & \textbf{94.08}\ppm0.15\\
    contrast          & 84.13 & \underline{91.27}\ppm0.07 & 88.59\ppm0.07 & 90.62\ppm0.08 & 91.03\ppm0.27 & \textbf{92.49}\ppm0.05\\
    elastic transform & 65.50 & 73.14\ppm0.11 & 69.73\ppm0.15 & 74.23\ppm0.14 & \underline{75.52}\ppm0.23 & \textbf{77.47}\ppm0.18\\
    pixelate          & 75.05 & 79.84\ppm0.07 & 79.33\ppm0.03 & 80.03\ppm0.07 & \underline{80.86}\ppm0.17 & \textbf{82.59}\ppm0.08\\
    jpeg compression  & 72.61 & 77.21\ppm0.20 & 75.75\ppm0.08 & 77.48\ppm0.09 & \underline{78.21}\ppm0.23 & \textbf{79.10}\ppm0.16\\
    \midrule
    \rowcolor{blue!15}
    Average & 76.03 & 81.27 & 79.84 & 82.26 & \underline{83.09} & \textbf{84.31}\\
    \bottomrule
    \end{tabular}}
    \caption{\textbf{Accuracy of TTA methods on CIFAR-10-C with ViT-L/14 visual encoder.} Performance is compared after 10 iterations.}
    \label{tab:cifar10_vit_l_14}
\end{table*}
\begin{table*}[h]
    \centering
    \resizebox{0.7\linewidth}{!}{
    \begin{tabular}{l|cccc|cc}
    \toprule
     & CLIP & TENT & CLIPArTT & \textbf{TTSGO} & WATT & \textbf{TTSGM} \\
     Multi-Template & \ding{55} & \ding{55} & \ding{55} & \ding{55} & \ding{51} & \ding{51}\\
    \midrule
    gaussian noise   & 30.59 & 37.79\ppm0.14 & 42.35\ppm0.21 & 45.96\ppm0.09 & \underline{48.47}\ppm0.29 & \textbf{49.85}\ppm0.00\\
    shot noise       & 34.55 & 44.01\ppm0.32 & 45.31\ppm0.21 & 48.17\ppm0.32 & \underline{51.02}\ppm0.28 & \textbf{52.41}\ppm0.19\\
    impulse noise    & 44.92 & 50.52\ppm0.32 & 54.43\ppm0.07 & 57.02\ppm0.25 & \underline{59.96}\ppm0.21 & \textbf{61.19}\ppm0.38\\
    defocus blur     & 48.81 & 58.02\ppm0.12 & 57.26\ppm0.10 & 59.50\ppm0.12 & \underline{62.04}\ppm0.34 & \textbf{63.55}\ppm0.10\\
    glass blur       & 23.47 & 28.34\ppm0.20 & 33.71\ppm0.11 & 36.92\ppm0.18 & \underline{40.87}\ppm0.22 & \textbf{42.96}\ppm0.22\\
    motion blur      & 50.78 & 58.27\ppm0.19 & 57.15\ppm0.25 & 58.64\ppm0.25 & \underline{61.50}\ppm0.31 & \textbf{62.99}\ppm0.14\\
    zoom blur        & 55.94 & 63.61\ppm0.19 & 62.29\ppm0.20 & 64.37\ppm0.15 & \underline{66.43}\ppm0.17 & \textbf{67.54}\ppm0.26\\
    snow             & 48.96 & 58.49\ppm0.04 & 58.95\ppm0.13 & 61.95\ppm0.28 & \underline{64.28}\ppm0.23 & \textbf{65.36}\ppm0.04\\
    frost            & 53.18 & 59.51\ppm0.01 & 59.58\ppm0.13 & 63.15\ppm0.12 & \underline{65.55}\ppm0.12 & \textbf{66.62}\ppm0.20\\
    fog              & 48.50 & 56.34\ppm0.06 & 54.68\ppm0.19 & 57.62\ppm0.09 & \underline{59.43}\ppm0.32 & \textbf{61.94}\ppm0.27\\
    brightness       & 60.44 & 70.95\ppm0.21 & 70.24\ppm0.18 & 72.55\ppm0.19 & \underline{74.71}\ppm0.27 & \textbf{76.04}\ppm0.13\\
    contrast         & 50.18 & 64.43\ppm0.12 & 65.71\ppm0.22 & 68.92\ppm0.04 & \underline{70.93}\ppm0.11 & \textbf{72.22}\ppm0.15\\
    elastic transform & 35.04 & 39.70\ppm0.05 & 41.06\ppm0.06 & 43.12\ppm0.32 & \underline{45.62}\ppm0.08 & \textbf{47.95}\ppm0.31\\
    pixelate         & 43.80 & 50.38\ppm0.26 & 50.64\ppm0.18 & 52.67\ppm0.09 & \underline{55.96}\ppm0.18 & \textbf{57.38}\ppm0.17\\
    jpeg compression & 39.08 & 46.55\ppm0.23 & 47.76\ppm0.17 & 50.45\ppm0.07 & \underline{53.34}\ppm0.05 & \textbf{54.01}\ppm0.12\\
    \midrule
    \rowcolor{blue!15}
    Average & 44.55 & 52.46 & 53.41 & 56.07 & \underline{58.67} & \textbf{60.13}\\
    \bottomrule
    \end{tabular}}
    \caption{\textbf{Accuracy of TTA methods on CIFAR-100-C with ViT-L/14 visual encoder.} Performance is compared after 10 iterations.}
    \label{tab:cifar100_vit_l_14}
\end{table*}
\begin{table*}[h]
    \centering
    \resizebox{0.7\textwidth}{!}{
    \begin{tabular}{l|ccccc|cc}
    \toprule
     & CLIP & TENT & CLIPArTT & LoRA & \textbf{TTSGO} & WATT & \textbf{TTSGM}\\
     Multi-Template & \ding{55} & \ding{55} & \ding{55} & \ding{55} & \ding{55} & \ding{51} & \ding{51}\\
    \midrule
    Caltech & 92.17 & \textbf{93.50}\ppm0.06 & 91.86\ppm0.12 & \underline{92.21}\ppm0.08 & 92.18\ppm0.20 & 90.94\ppm0.22 & 90.86\ppm0.13\\
    DTD & 44.50 & 44.29\ppm0.33 & 44.19\ppm0.44 & 44.78\ppm0.24 & 45.78\ppm0.12 & \underline{47.73}\ppm0.03 & \textbf{48.46}\ppm0.29\\
    EuroSAT & 43.27 & 47.90\ppm0.13 & 49.83\ppm0.11 & 61.96\ppm0.44 & \underline{67.54}\ppm0.44 & 65.49\ppm0.17 & \textbf{70.26}\ppm0.21\\
    Aircraft & 23.07 & 22.83\ppm0.32 & 22.49\ppm0.49 & 24.12\ppm0.43 & 24.29\ppm0.20 & \underline{24.67}\ppm0.22 & \textbf{25.41}\ppm0.37\\
    Flowers & 66.06 & 66.25\ppm0.26 & 62.77\ppm0.41 & 67.15\ppm0.04 & 67.32\ppm0.36 & \underline{67.78}\ppm0.19 & \textbf{68.78}\ppm0.22\\
    Food & 83.15 & 83.64\ppm0.04 & 82.38\ppm0.07 & 83.22\ppm0.03 & 83.46\ppm0.08 & \underline{83.81}\ppm0.03 & \textbf{83.97}\ppm0.05\\
    Pets & 87.27 & 87.03\ppm0.29 & 85.15\ppm0.14 & 87.64\ppm0.04 & 88.16\ppm0.03 & \textbf{88.39}\ppm0.19 & \underline{88.31}\ppm0.06 \\
    Cars & 65.32 & 65.24\ppm0.13 & 64.45\ppm0.08 & \underline{65.41}\ppm0.11 & 65.26\ppm0.12 & 65.23\ppm0.30 & \textbf{65.52}\ppm 0.17\\
    SUN & 62.24 & 62.96\ppm0.03 & 62.27\ppm0.27 & 62.89\ppm0.03 & 63.39\ppm0.16 & \underline{64.79}\ppm0.09 & \textbf{65.04}\ppm0.11\\
    UCF & 63.79 & 65.33\ppm0.08 & 63.92\ppm0.12 & 64.60\ppm0.15 & 64.97\ppm0.29 & \underline{66.47}\ppm0.23 & \textbf{67.37}\ppm0.31\\
    \midrule
    \rowcolor{blue!15}
    Average & 63.08 & 63.89 & 62.93 & 65.40 & 66.24 & \underline{66.53} & \textbf{67.40}\\
    \bottomrule
    \end{tabular}}
    \caption{\textbf{Accuracy of TTA methods on 10 fine-grained classification datasets with ViT-B/16 visual encoder.} Performance is compared after 10 iterations.}
    \label{tab:zero_shot_suite_vit_b_16}
\end{table*}
\begin{table*}[h]
    \centering
    \resizebox{0.7\textwidth}{!}{
    \begin{tabular}{l|cccc|cc}
\toprule
 & CLIP & TENT & CLIPArTT & \textbf{TTSGO} & WATT & \textbf{TTSGM} \\
 Multi-Template & \ding{55} & \ding{55} & \ding{55} & \ding{55} & \ding{51} & \ding{51}\\
\midrule
Caltech & 93.27 & \textbf{93.97}\ppm0.13 & 92.75\ppm0.14 & 93.52\ppm0.13 & 93.50\ppm0.08 & \underline{93.70}\ppm0.17 \\
DTD & 51.89 & 52.72\ppm0.17 & 52.23\ppm0.06 & 56.21\ppm0.17 & \underline{58.25}\ppm0.29 & \textbf{59.24}\ppm0.27 \\
EuroSAT & 54.43 & 56.95\ppm0.51 & 60.33\ppm0.11 & 67.13\ppm0.40 & \textbf{68.38}\ppm0.16 & \underline{68.14}\ppm0.10 \\
Aircraft & 30.30 & 29.75\ppm0.04 & 29.88\ppm0.22 & 32.61\ppm0.11 & \underline{33.15}\ppm0.26 & \textbf{33.71}\ppm0.11 \\
Flowers & 75.84 & 75.50\ppm0.17 & 75.06\ppm0.13 & 75.72\ppm0.50 & \underline{76.17}\ppm0.64 & \textbf{76.23}\ppm0.39 \\
Food & 88.24 & 88.82\ppm0.02 & 88.21\ppm0.05 & 88.95\ppm0.11 & \underline{89.67}\ppm0.08 & \textbf{89.84}\ppm0.06 \\
Pets & 92.45 & 92.93\ppm0.08 & 92.20\ppm0.10 & 93.39\ppm0.17 & \textbf{93.61}\ppm0.17 & \underline{93.32}\ppm0.31 \\
Cars & 76.15 & 76.23\ppm0.05 & 76.42\ppm0.02 & 76.42\ppm0.12 & \textbf{76.97}\ppm0.06 & \underline{76.93}\ppm0.18 \\
SUN & 66.21 & 66.87\ppm0.07 & 66.40\ppm0.07 & 68.96\ppm0.04 & \underline{69.65}\ppm0.07 & \textbf{70.00}\ppm0.20 \\
UCF & 70.92 & 71.53\ppm0.13 & 70.79\ppm0.04 & 73.05\ppm0.14 & \underline{74.15}\ppm0.25 & \textbf{74.53}\ppm0.31 \\
\midrule
\rowcolor{blue!15}
Average & 69.97 & 70.53 & 70.43 & 72.60 & \underline{73.35} & \textbf{73.56} \\
\bottomrule
\end{tabular}
}
    \caption{\textbf{Accuracy of TTA methods on 10 fine-grained classification datasets with ViT-L/14 visual encoder.} Performance is compared after 10 iterations.}
    \label{tab:zero_shot_suite_vit_l_14}
\end{table*}

% \noindent \textbf{Varying corruption severity.}
% \input{tables/cifar10_severity_vit_l_14}
%%%
\section{Feature space visualization.}
\begin{figure*}[!t]
  \centering
    \includegraphics[width=\linewidth]{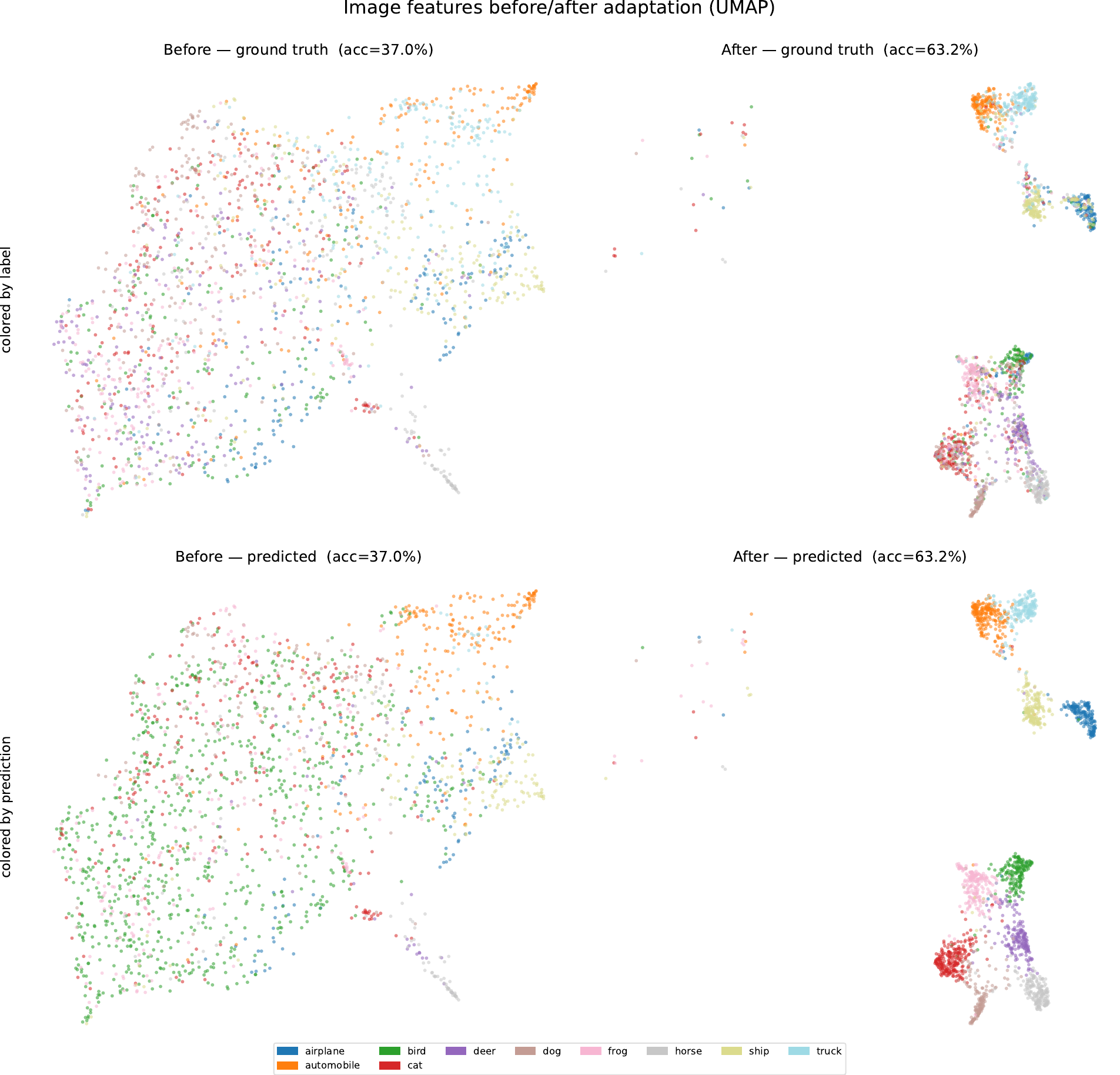}
    \caption{\textbf{Feature space evolution before and after TTSGM adaptation.}}
    \label{fig:umap_features}
\end{figure*}

To qualitatively assess how TTSGM reshapes the model's representation space under distribution shift, we visualize CLIP image features before and after adaptation using UMAP, projected jointly to ensure a shared coordinate system across both conditions. \cref{fig:umap_features} shows the resulting 2D embeddings on CIFAR-10-C, colored both by ground-truth label (top row) and by the model's predicted class (bottom row). Before adaptation, image features form a single entangled cluster with substantial overlap across classes, consistent with the low zero-shot accuracy under corruption ($37.0\%$). After adaptation with TTSGM, features reorganize into well-separated, class-coherent clusters, and classification accuracy improves to $63.2\%$. Notably, the close visual correspondence between the label-colored and prediction-colored embeddings after adaptation indicates that the emerging clusters are not merely an artifact of the projection but reflect genuine improvements in class separability that translate directly into more accurate predictions. This supports our central hypothesis: by sparsely updating the parameters most consistently implicated across templates, TTSGM drives meaningful structural change in the representation space rather than superficial logit-level adjustments.

\section{Performance under class imbalance.}
Following the imbalanced TTA evaluation protocol introduced by CLIPArTT, we evaluate in~\cref{tab:imbalanced} different TTA methods under extreme batch imbalance by restricting each batch to only $C\in\{2,3,4,5\}$ randomly chosen classes. As shown in~\cref{tab:imbalanced}, TENT is the most robust to class imbalance, as it does not rely on inter-sample similarity and is therefore less sensitive to batch composition. Transductive methods, including CLIPArTT, WATT, and TTSGM, are all more affected, since their pseudo-target construction depends on image-to-image and text-to-text similarities, which become unreliable when only a subset of classes is present in the batch. TTSGM is the most impacted among transductive methods. Because it updates a larger set of visual encoder parameters than normalization-only methods, the corrupted gradient signal induced by biased pseudo-targets propagates more broadly through the model, amplifying the degradation compared to more conservative adaptation strategies.

\begin{table*}[t]
    \centering
    \resizebox{\textwidth}{!}{
    \begin{tabular}{l|cccc|cccc|cccc|cccc}
    \toprule
    Method & \multicolumn{4}{c|}{TENT} & \multicolumn{4}{c|}{CLIPArTT} & \multicolumn{4}{c|}{WATT} & \multicolumn{4}{c}{TTSGM}\\
    \midrule
     & 2 & 3 & 4 & 5 & 2 & 3 & 4 & 5 & 2 & 3 & 4 & 5 & 2 & 3 & 4 & 5 \\
    \midrule
    brightness        & \textbf{94.52}\ppm0.29 & \textbf{92.89}\ppm0.19 & \textbf{91.35}\ppm0.40 & \textbf{89.99}\ppm0.23 & 70.08\ppm0.20 & 77.54\ppm0.31 & 80.25\ppm0.04 & 82.04\ppm0.07 & 46.59\ppm0.65 & 62.99\ppm0.74 & 72.05\ppm0.47 & 77.36\ppm0.28 & 34.67\ppm0.62 & 49.79\ppm1.00 & 62.21\ppm0.30 & 71.44\ppm0.44 \\
    contrast          & \textbf{90.32}\ppm0.75 & \textbf{87.24}\ppm0.57 & \textbf{84.65}\ppm0.51 & \textbf{82.74}\ppm0.79 & 62.59\ppm0.25 & 69.57\ppm1.17 & 72.80\ppm0.47 & 74.19\ppm0.49 & 42.38\ppm0.42 & 55.10\ppm0.44 & 63.04\ppm0.62 & 68.21\ppm0.62 & 32.51\ppm0.12 & 45.84\ppm1.30 & 57.89\ppm0.90 & 66.56\ppm0.57 \\
    defocus blur      & \textbf{89.37}\ppm0.43 & \textbf{85.71}\ppm0.97 & \textbf{82.41}\ppm0.20 & \textbf{80.55}\ppm0.97 & 59.58\ppm0.38 & 67.61\ppm0.78 & 70.32\ppm0.52 & 72.42\ppm0.60 & 40.89\ppm0.38 & 54.30\ppm0.17 & 62.70\ppm0.16 & 67.61\ppm0.82 & 30.49\ppm0.10 & 43.14\ppm0.90 & 54.51\ppm0.70 & 62.69\ppm0.25 \\
    elastic transform & \textbf{87.86}\ppm0.27 & \textbf{81.81}\ppm0.25 & \textbf{77.49}\ppm0.78 & \textbf{75.37}\ppm0.65 & 49.61\ppm0.31 & 57.59\ppm1.59 & 61.49\ppm0.43 & 64.55\ppm0.54 & 39.77\ppm0.14 & 50.13\ppm0.83 & 57.08\ppm0.54 & 61.66\ppm0.29 & 30.91\ppm0.33 & 42.15\ppm1.60 & 51.54\ppm1.00 & 58.39\ppm0.73 \\
    fog               & \textbf{91.04}\ppm0.41 & \textbf{87.15}\ppm0.90 & \textbf{84.04}\ppm0.08 & \textbf{81.55}\ppm0.91 & 56.73\ppm0.55 & 65.46\ppm1.45 & 68.42\ppm0.76 & 70.60\ppm0.34 & 42.40\ppm0.38 & 54.24\ppm0.26 & 60.93\ppm0.77 & 66.29\ppm0.53 & 33.09\ppm0.14 & 44.55\ppm0.80 & 54.08\ppm0.10 & 62.79\ppm0.68 \\
    frost             & \textbf{91.84}\ppm0.25 & \textbf{88.37}\ppm0.48 & \textbf{85.53}\ppm0.38 & \textbf{83.57}\ppm0.35 & 58.31\ppm0.27 & 67.18\ppm0.89 & 70.86\ppm0.15 & 74.06\ppm0.16 & 43.22\ppm0.44 & 57.83\ppm0.40 & 65.46\ppm0.37 & 70.80\ppm0.11 & 31.64\ppm0.42 & 45.89\ppm0.10 & 57.03\ppm0.20 & 65.45\ppm0.50 \\
    gaussian noise    & \textbf{57.97}\ppm1.64 & \textbf{52.19}\ppm1.93 & 46.32\ppm0.63 & 45.56\ppm1.46 & 44.75\ppm0.67 & 50.72\ppm1.15 & \textbf{53.91}\ppm1.24 & \textbf{56.51}\ppm0.07 & 33.90\ppm0.45 & 43.53\ppm0.56 & 49.15\ppm0.70 & 54.34\ppm0.31 & 28.49\ppm0.68 & 37.77\ppm0.60 & 44.69\ppm1.00 & 50.09\ppm0.51 \\
    glass blur        & \textbf{76.37}\ppm0.25 & \textbf{67.91}\ppm1.68 & \textbf{62.26}\ppm0.98 & \textbf{59.46}\ppm1.79 & 45.94\ppm0.63 & 52.62\ppm1.54 & 55.52\ppm0.64 & 58.41\ppm0.42 & 36.10\ppm0.42 & 45.03\ppm0.85 & 51.32\ppm0.51 & 56.17\ppm0.75 & 29.83\ppm1.05 & 40.59\ppm1.00 & 48.75\ppm0.30 & 54.35\ppm0.45 \\
    impulse noise     & \textbf{62.20}\ppm1.82 & \textbf{57.38}\ppm2.47 & \textbf{53.44}\ppm1.07 & 52.04\ppm0.57 & 44.92\ppm0.45 & 50.49\ppm1.05 & 51.61\ppm1.43 & \textbf{53.84}\ppm0.66 & 33.56\ppm0.11 & 42.86\ppm0.42 & 46.46\ppm0.91 & 51.15\ppm0.15 & 28.93\ppm0.33 & 39.60\ppm0.10 & 44.92\ppm1.20 & 50.47\ppm0.23 \\
    jpeg compression  & \textbf{79.44}\ppm0.11 & \textbf{74.46}\ppm0.96 & \textbf{69.76}\ppm0.65 & \textbf{67.27}\ppm0.69 & 49.51\ppm0.84 & 56.52\ppm1.03 & 57.84\ppm0.60 & 59.82\ppm0.27 & 35.50\ppm0.28 & 47.22\ppm0.05 & 52.48\ppm0.46 & 57.29\ppm0.37 & 27.78\ppm0.53 & 38.95\ppm0.10 & 46.91\ppm0.50 & 53.86\ppm0.32 \\
    motion blur       & \textbf{83.25}\ppm1.05 & \textbf{80.32}\ppm1.26 & \textbf{76.77}\ppm0.15 & \textbf{74.15}\ppm1.08 & 59.05\ppm0.67 & 66.61\ppm1.12 & 69.03\ppm0.28 & 71.61\ppm0.22 & 40.63\ppm0.38 & 53.64\ppm0.14 & 60.56\ppm0.74 & 66.16\ppm0.32 & 30.78\ppm0.58 & 44.76\ppm0.90 & 54.67\ppm0.70 & 62.79\ppm0.56 \\
    pixelate          & \textbf{77.34}\ppm1.75 & \textbf{72.14}\ppm0.87 & \textbf{68.94}\ppm1.11 & \textbf{66.49}\ppm1.08 & 50.49\ppm0.41 & 57.93\ppm1.54 & 60.13\ppm0.84 & 61.65\ppm0.57 & 37.26\ppm0.47 & 48.51\ppm0.72 & 55.12\ppm0.21 & 59.96\ppm0.77 & 29.57\ppm0.28 & 41.73\ppm1.10 & 51.48\ppm0.40 & 57.54\ppm0.73 \\
    shot noise        & \textbf{64.32}\ppm0.85 & \textbf{58.54}\ppm2.27 & 52.46\ppm1.11 & 51.46\ppm1.01 & 47.47\ppm0.17 & 52.89\ppm1.48 & \textbf{56.23}\ppm0.84 & \textbf{59.32}\ppm0.60 & 35.68\ppm0.26 & 44.18\ppm0.35 & 50.23\ppm1.19 & 55.67\ppm0.56 & 30.02\ppm0.44 & 38.81\ppm1.00 & 45.73\ppm0.50 & 51.98\ppm0.62 \\
    snow              & \textbf{91.14}\ppm1.03 & \textbf{87.60}\ppm0.58 & \textbf{84.36}\ppm0.28 & \textbf{82.21}\ppm0.31 & 57.32\ppm0.57 & 65.43\ppm0.64 & 69.49\ppm0.56 & 71.69\ppm0.48 & 44.62\ppm0.22 & 58.38\ppm0.58 & 65.32\ppm0.63 & 69.54\ppm0.14 & 33.39\ppm0.11 & 46.30\ppm0.90 & 56.99\ppm0.60 & 64.45\ppm0.66 \\
    zoom blur         & \textbf{87.33}\ppm0.55 & \textbf{84.72}\ppm1.21 & \textbf{81.49}\ppm0.51 & \textbf{79.03}\ppm0.64 & 56.61\ppm0.43 & 65.72\ppm1.16 & 69.48\ppm0.03 & 71.68\ppm0.33 & 41.51\ppm0.36 & 55.44\ppm0.54 & 63.28\ppm0.83 & 68.30\ppm0.51 & 32.20\ppm0.73 & 44.39\ppm0.80 & 55.57\ppm0.80 & 63.24\ppm0.20 \\
    \midrule
    \rowcolor{blue!15}Average & \textbf{81.62} & \textbf{77.23} & \textbf{73.42} & \textbf{71.43} & 54.20 & 61.59 & 64.49 & 66.83 & 39.60 & 51.56 & 58.35 & 63.37 & 30.95 & 42.95 & 52.46 & 59.74\\
    \bottomrule
    \end{tabular}
    }
    \caption{\textbf{Accuracy of TTA methods under class imbalance on CIFAR-10-C.} Results are reported for varying numbers of effective classes per batch (2--5). Bold indicates the best result per corruption and number of effective classes.}
    \label{tab:imbalanced}
\end{table*}

\end{document}